\documentclass[pdflatex,sn-vancouver-num]{sn-jnl}

\usepackage{graphicx}%
\usepackage{multirow}%
\usepackage{amsmath,amssymb,amsfonts}%
\usepackage{amsthm}%
\usepackage{mathrsfs}%
\usepackage[title]{appendix}%
\usepackage{xcolor}%
\usepackage{textcomp}%
\usepackage{manyfoot}%
\usepackage{booktabs}%
\usepackage{algorithm}%
\usepackage{algorithmicx}%
\usepackage{algpseudocode}%
\usepackage{listings}%

\usepackage{caption}%
\usepackage[nolist]{acronym}%

\theoremstyle{thmstyleone}%

\theoremstyle{thmstyletwo}%

\theoremstyle{thmstylethree}%

\begin{document}

%\title[Article Title]{$R^2L$: Quality, Drift, and Homogenization in Automated Peer Review with Consumer-Size LLMs}
%\title[Article Title]{$R^2L$: Consumer-Size LLMs Are Not Yet Reliable Enough to Replace Human Input in Peer Review}
\title[Article Title]{Capable but Unreliable: Automated Scientific Peer Review with Consumer-Size LLMs}

\author*[1]{\fnm{David} \sur{Exler}}\email{david.exler@kit.edu}
\equalcont{These authors contributed equally to this work.}
\author[1]{\fnm{Martin} \sur{Krüger}}\email{martin.krueger2@kit.edu}
\equalcont{These authors contributed equally to this work.}
\author[1]{\fnm{Markus} \sur{Reischl}}\email{markus.reischl@kit.edu}

\affil[1]{\orgdiv{Institute for Automation and Applied Informatics (IAI)}, \orgname{Karlsruhe Institute of Technology (KIT)}, \orgaddress{\street{Hermann-von-Helmholtz-Platz 1}, \city{Eggenstein-Leopoldshafen}, \postcode{76344}, \state{Baden-Württemberg}, \country{Germany}}}


\abstract{With the rising prevalence of Large Language Models (LLMs), their potential to support researchers in scientific writing is becoming more evident.
Recent research has brought forth various scientific assistant models.
These models raise the question of whether human input remains essential to the peer review or whether LLMs are a suitable substitute.
As data privacy concerns drive researchers toward locally deployed models, investigating smaller models' capabilities, reliability, and systematic failures is necessary.
Thus, we present the "Review Rewrite Loop",($R^2L$)\footnote{The $R^2L$ %was used only to generate the data analyzed in this study. It was not used to write, review, or revise this manuscript.}
was not used to write, review, or revise this manuscript.} a pipeline to iteratively refine scientific texts, simulating the peer review, without any human input.
We apply the $R^2L$ to human-written articles and analyze the generated texts regarding quality, similarity, and failures.
The rewritten articles drift away from the original submission but do not converge toward each other.
Although quality does not improve reliably, the models display the capability to do so, with at least one rewritten article scoring higher than the human baseline for every article.
Meanwhile, we identify multiple recurring failure modes, including premature termination, generating a review rather than an article, endless repetition, manipulative statements, and degeneration into incoherent output.
We conclude that consumer-size LLMs are not sufficiently reliable to replace human input to the peer review and that miniaturization efforts need to be continued for LLMs independent of external servers to fulfill their potential as valuable tools for researchers.}


%%\pacs[MSC Classification]{35A01, 65L10, 65L12, 65L20, 65L74}

\maketitle
\newpage
\begin{acronym}
    \acro{llm}[LLM]{Large Language Model}
    \acro{mae}[MAE]{Mean Absolute Error}
    \acro{nn}[NN]{Neural Network}
    \acro{pipe}[$R^2L$]{"Review Rewrite Loop"}
    \acro{hjaq}[HCQA]{Human-Calibrated Quality Assessment}
\end{acronym}
\section{Introduction}\label{sec1}
\acp{llm} have become a crucial tool for scientists. 
Transforming multiple aspects of the research workflow, they are particularly helpful in outlining papers~\cite{smith2024ten}, writing details~\cite{huang2023role}, summarizing information~\cite{fonseca-cohen-2024-large-language, doneva2024large}, extracting structured information from scientific literature~\cite{ICLR2025_8cb240de, agarwal2024litllms, bolanosArtificialIntelligenceLiterature2024, dagdelen2024structured, exler2026knowledgeextraction, konet2024performance}, and enhancing written text for different aspects such as grammar, readability, and coherence~\cite{khalifaUsingArtificialIntelligence2024a, golanArtificialIntelligenceAcademic2023}.
While \acp{llm} allow especially non-native English speakers to enhance their clarity, grammar, and style~\cite{giglioUseArtificialIntelligence2023,ingleyLeveragingAITools2023}, they also accelerate the writing process for native speakers.

\ac{llm} use also comes with downsides: \ac{llm}-assisted writing can influence the authors' opinions throughout the writing process~\cite{jakeschCoWritingOpinionatedLanguage2023}, written text can suffer from reduced diversity~\cite{padmakumarDoesWritingLanguage2024, doshiGenerativeAIEnhances2024}, hallucination~\cite{Ji_2023, waltersFabricationErrorsBibliographic2023, huangSurveyHallucinationLarge2025}, and factual incorrectness~\cite{hendrycks2021MMLU, lin2022truthfulqa, BenderLLMQuality, GilsonLLMQuality}.

During peer review, \acp{llm} also serve as a powerful tool for reviewers, summarizing sections, finding errors, and suggesting improvements~\cite{DeepReview, Openreviewer, SEA}. 
In this context, Gao et al.~\cite{gaoMMReviewMultidisciplinaryMultimodal2025} propose a benchmark to compare the review quality of \acp{llm} and show that reviewing performance is systematically different across model scale and scientific discipline. 
While research reveals that GPT-4 reviewer comments show overlap with human reviews~\cite{liang2024feedback}, other analyses show that \ac{llm}-generated reviews can underrepresent subtle methodological weaknesses~\cite{zhouLLMReliableReviewer2024}.

Peer review consumes substantial researcher time~\cite{aczel2021billion}, and estimates show that reviewers are increasingly relying on \acp{llm} to generate or substantially modify texts~\cite{liangMappingIncreasingUse2024, russoAIReviewLottery2025} and indicate that at least 15.8\% of ICLR Reviews in 2024 were written with \ac{llm} assistance~\cite{russoAIReviewLottery2025}.
Case reports document individual instances of suspected AI-generated reviews and the difficulty of addressing them~\cite{lovecchio2025personal}.
Similar increases are observed on the author side~\cite{ DelvingLLMassistedWriting}. 

Prior work has largely focused on evaluating the quality of \ac{llm}-generated reviews and discussing the ethical implications of AI-assisted peer review~\cite{bozkurt2026artificial, miao2023ethical,hosseini2023fighting}.
Another study investigates the systematic biases that iterative \ac{llm}-based review and revision processes can introduce~\cite{li2025llmREVal}.
Studies on the interaction between two separate \ac{llm} agents show that such interactions can lead to repetitive results, hallucination, and compounding errors~\cite{maiti2025convergence, shekkizhar2026echoing,li2025beyond}. 
These settings are comparable to an automated peer review loop, as each iteration depends solely on the previous output and both agents lack a corrective human signal. 

Consumer-size open-source models small enough to deploy locally are especially interesting, as authors and reviewers can be sure no sensitive unpublished data is uploaded to external servers.
For such models, two questions remain: (1) Does an \ac{llm}-based review-rewrite process improve manuscript quality? (2) How do homogenization, semantic drift, and systematic errors accumulate over review-rewrite iterations?
To address the open questions, we explore the influence of \ac{llm}-based review processes on the quality and similarity of scientific papers by iteratively refining human-written paper submissions and tracking the development of quality, drift, homogenization, and systematic errors over the iterations.

Restricting the study to consumer-size models also makes this study reproducible without access to large-scale computing resources.
In particular, we create the automated \ac{pipe} that combines recent \ac{llm} reviewer models with instruction-tuned models to rewrite the articles.
Our aim is to investigate the capability and reliability of current consumer-size models to improve a manuscript, and to characterize their failure modes.

Using this \ac{pipe} on real articles, we investigate four aspects of the iterative review-rewrite process. 
First, we examine whether recent consumer-size \acp{llm} can produce complete papers. 
Second, we examine the \acp{pipe} impact on manuscript quality. 
Third, we track content drift relative to the original submission.
Fourth, we investigate whether independently written manuscripts converge in content and style under the same review-rewrite configuration.

Specifically, we offer the following contributions:

\begin{itemize}
    \item We develop a novel pipeline to benchmark \ac{llm}-based review processes and study their impact.
    \item We use our pipeline to measure the reliability and capability of consumer-size \acp{llm} for scientific writing and find that the models display capability, but not reliability.
    Model miniaturization, low-scale model training strategies, and other research on improving the reliability of smaller \acp{llm} are imperative to ensure independence from commercial \ac{llm} services for researchers. 
    \item Without a corrective human signal to break the chain of generated inputs to the statistical process, consumer-size models in iterative settings do not perform well.
    \item Model selection has a higher impact on the text quality than increasing the number of iterations.
    \item By manually assessing generated texts, we identify and quantify five recurring failure modes in automated scientific writing: termination, reviewing instead of rewriting, repetition, manipulation, and text degeneration. At least one of these failures occurs in 18.6\% of the manually assessed articles.
    \item Some of the identified failures remain undetected by conventional text filters and occur within otherwise coherent manuscripts, highlighting the need for attentive human validation.

\end{itemize}

\section{Theory} \label{sec:theory}
\subsection{Overview}
To analyze generated papers, we assess the effects of an automated review-rewrite process from two perspectives: manuscript quality and textual change. 
While manuscript quality captures whether a review improves the text, textual change captures how the manuscript changes over successive iterations and in what respect.
The following sections introduce the theoretical background of individual metrics that help to answer those questions.

\subsection{Human-Calibrated Quality Assessment} \label{sec:theory_hcq}
Because manually assessing large amounts of text is tedious, automated methods are required to measure textual quality. 
\acp{llm} enable quick paper evaluation but are poorly calibrated to human judgment and unreliable.
One solution is LLM-Rubric, a method to evaluate text quality in close alignment with human reviewers~\cite{LLM-Rubric}.
Human reviewers, as well as \acp{llm}, first assign multidimensional scores to texts based on a set of questions regarding different quality aspects.
Then a fully connected feed-forward \ac{nn} is trained to predict the human score based on the \ac{llm} scores.
The deviation between the predicted scores $\hat{y}_j$ and human scores $y_j$ across $N$ articles is measured using the \ac{mae}:
\[
\mathrm{MAE} = \frac{1}{N}\sum_{j=1}^{N} \left| \hat{y}_j - y_j \right|.
\]
This \ac{nn} can then be used to replace or assist human quality assessment.

\subsection{Similarity Metrics} \label{sec:theory_sim_met}
When measuring text change during the automated review process, we can express two distinct effects with the same formalism. Drift, which describes the change of an article compared to the original work, can be analyzed by measuring the similarity 
\[S(x_i,x_0)\]
between an article $x_i$ and the original submission $x_0$. $S$ can be calculated as the difference for any aspect of the manuscript
\[ S=f(M(x_a),M(x_b)),\]
where $M(x)$ is a metric describing one aspect of an article, and $f(a,b)$ captures the difference between two metrics.
Homogenization, on the other hand, can be captured using the same similarity measure
\[S(x_i,y_i),\]
where $x_i$ and $y_i$ denote two different articles at the same rewrite iteration.

Term frequency--inverse document frequency (TF-IDF) similarity \cite{sparck1972statistical} compares the term distributions of two texts, weighting distinctive terms higher than common ones. We use it to measure lexical overlap and shared terminology. Computed as the cosine similarity between the TF-IDF vectors of two texts, it ranges from 0 (no shared terms) to 1 (identical term distribution).

Both TF-IDF and BERTScore (Appendix~\ref{app:bertscore}) react primarily to what a text
is about. Burrows' Delta ($\Delta$)~\cite{burrowsDeltaMeasureStylistic2002} offers an option to analyze how it is written, based on the relative frequencies of the most frequent tokens of the corpus.
These high-frequency tokens are almost exclusively function words and serve as a marker for style largely independent of the topic. A value of zero means that two documents use the considered words in exactly the same
proportions. Higher values indicate more distinct styles. Since $\Delta$ is based on relative frequencies, it compensates for the length differences between the versions \cite{evertUnderstandingExplainingDelta2017}. While it was designed to separate human authors, we use it to test whether independently written articles converge toward a common stylistic profile during the review process.

\section{Methodology} \label{sec:meth}
\subsection{Overview}
The goal of this study is to assess how capable and reliable small \acp{llm} are at scientific writing.
To this end, we study how an automated, iterative review process affects scientific manuscripts. 
We examine whether the quality of real human submissions improves over successive review-rewrite iterations, and how far the articles drift from their original and converge toward each other.

\begin{figure} [h!]
    \centering
    \includegraphics[width=0.8\linewidth]{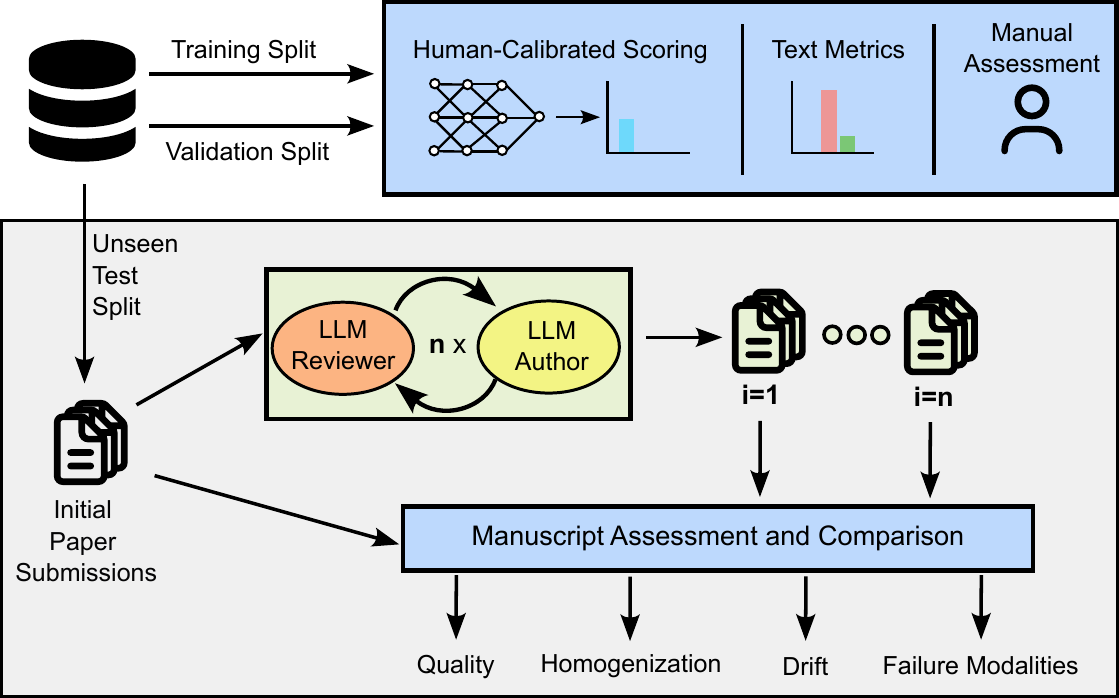}
    \caption{
Leveraging the $Re^2$ peer review dataset, we train an \ac{nn} to perform human-calibrated scoring from \ac{llm} predictions and combine it with additional text-based metrics to evaluate scientific manuscripts. Initial paper submissions from an unseen dataset split are used in an autonomous \ac{llm}-based review process, the \ac{pipe}. 
All intermediate rewritten versions $1,\dots,n$, as well as the initial paper submissions, are fed to the evaluation pipeline for manuscript assessment and comparison to analyze quality, homogenization, and drift.}
    \label{fig:block}
\end{figure}

Figure~\ref{fig:block} depicts the workflow of this study. 
Using a Training Split of articles and human scores from the $Re^2$ dataset\cite{ReviewDataset}, we train a fully connected feed-forward \ac{nn} for human-calibrated scoring based on \ac{llm} predictions, as done in~\cite{LLM-Rubric} (Section~\ref{Sec:meth_hcqa}). 
We validate this metric using a Validation Split and apply it to an Unseen Test Split of 10 papers.% (Section~\ref{Sec:meth_hcqa}).
This Human-Calibrated Scoring is supplemented by traditional Text Metrics: the TF-IDF as well as the Burrows' Delta $\Delta$ to capture lexical overlap, semantic similarity, and writing style (Section~\ref{sec:meth:text_met}). 
Beyond the individual metrics, their disagreement also provides valuable information: a drop in lexical overlap accompanied by stable semantic similarity indicates a paraphrase, whereas a simultaneous drop in both indicates that content has been lost or replaced. 
Furthermore, we perform a fine-grained Manual Assessment on a random subset of 10\% of all written papers (Section~\ref{sec:meth:manual_asses}) to analyze different Failure Modalities of the \ac{llm} authors.
With these evaluation tools, we take initial paper submissions from an unseen dataset split and track the development of the article in an autonomous and iterative review process.
To this end, an \ac{llm}-\textit{Reviewer} and an \ac{llm}-\textit{Author} iteratively refine a submission $n$ times, yielding $n$ refined papers.
We name this iterative process the \acf{pipe}.
The individual rewritten iterations and the initial paper submissions are the basis for an extensive manuscript assessment and comparison yielding information on quality, homogenization, and drift. We provide the full code for \ac{pipe} and its evaluation.\footnote{\url{https://github.com/DavidExler/R2L}}

\noindent

\subsection{LLM-Setup} \label{llm-setup}
\begin{figure}[h]
    \centering
    \includegraphics[width=0.6\linewidth]{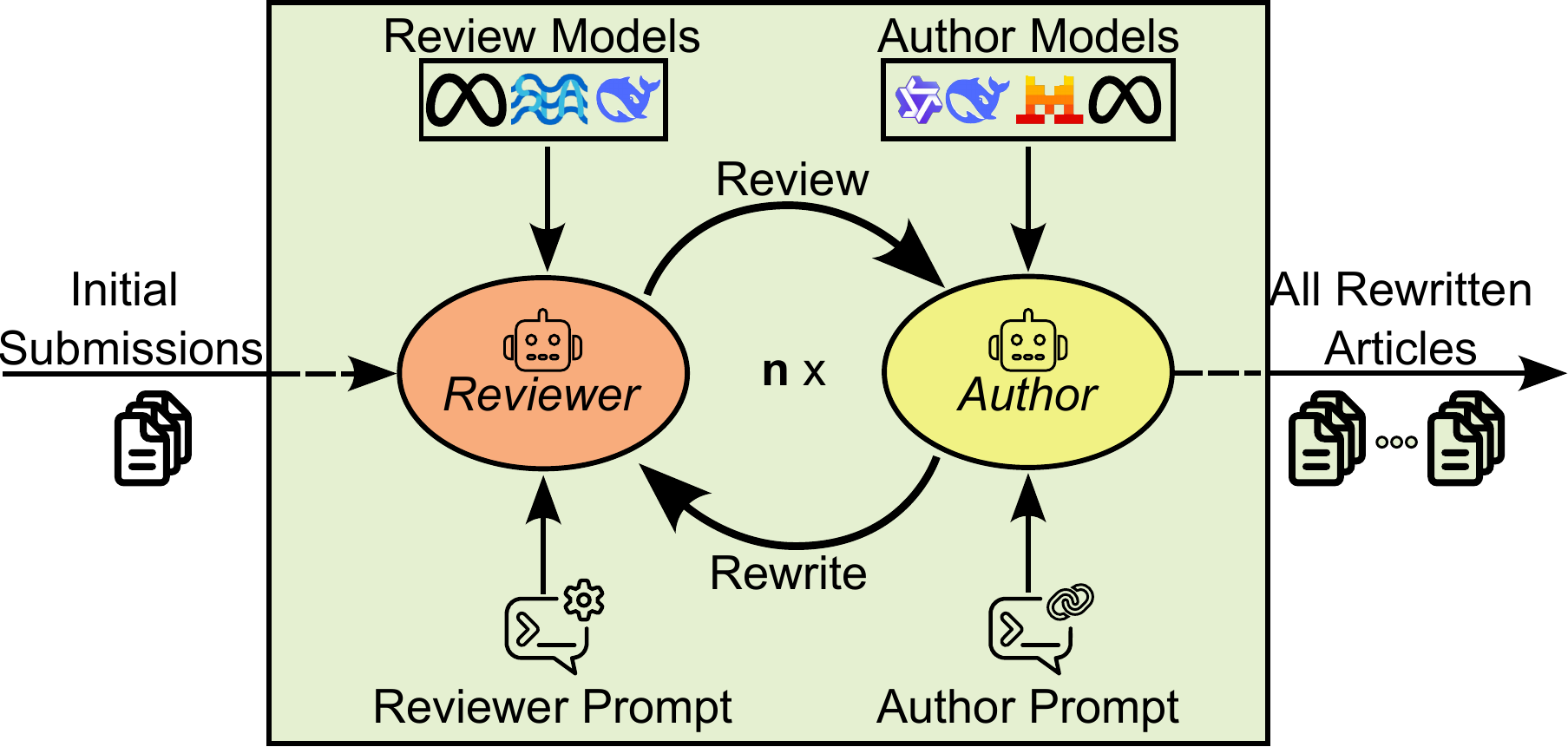}
    \caption{\ac{pipe}-setup, comprising a \textit{Reviewer} module to review a given article and an \textit{Author} module to rewrite the article based on the reviews iteratively.}
    \label{fig:llm_setup}
\end{figure}

Our experimental setup, the \ac{pipe}, comprises two \ac{llm} modules: (1) a \textit{Reviewer} module, designed to simulate the scientific peer review process, and (2) an \textit{Author} module, which simulates the revision process by addressing reviewer feedback. 
Because we want to assess the general idea of an automated peer review process, we systematically vary the \acp{llm} used in both modules across runs.
We restrict our choice of \acp{llm} to open-source models of moderate size (7B-8B parameters) to ensure reproducibility on consumer-grade hardware.
This restriction also ensures transparency and computational feasibility when running the \ac{pipe}.
Figure~\ref{fig:llm_setup} illustrates the \ac{pipe}-setup.

Given some initial, human-written submissions, provided in Markdown or plain text, the framework performs multiple iterations of an automated peer review process.
The \textit{Reviewer} module includes state-of-the-art open-source \acp{llm}, finetuned for human-like reviews. 
Table~\ref{tab:review_llms} lists these review models. 
We adopt the system prompts proposed by the authors (see Appendix~\ref{app:reviewer_prompts}) of the respective publications for each \textit{Reviewer} model and input one article to review at a time.
Figure~\ref{fig:llm_setup} refers to this as the reviewer prompt.

\begin{table}[h!]
    \centering
    \caption{Models included in the \textit{Reviewer} module.}
    \begin{tabular}{lcr}
         \textbf{Name} & \textbf{Abbreviation} & \textbf{Parameters} \\
         \midrule
         DeepReviewer-7B~\cite{DeepReview} & DR & 7B \\
         Llama-OpenReviewer-8B~\cite{Openreviewer} & OR & 8B \\
         SEA-E~\cite{SEA} & SEA & 7B \\
    \end{tabular}
    \label{tab:review_llms}
\end{table}

Further, we use some of the most well-received open-source base models of different origins in the \textit{Author} module. 
Table~\ref{tab:rewrite_llms} lists these base models.
The gathered models are finetuned for instruction following, so they are expected to closely follow the changes proposed by the \textit{Reviewer} module.
All \textit{Author} models use the same system prompt (Appendix~\ref{app:prompt}), with placeholders 
for the previous article version and its review.
Figure~\ref{fig:llm_setup} refers to this as the author prompt.
\begin{table}[h!]
    \centering
    \caption{Models included in the \textit{Author} module.}
    \begin{tabular}{lccr}
         \textbf{Name} & \textbf{Abbreviation} & \textbf{Parameters} \\
         \midrule
         DeepSeek-R1-Distill-Qwen-7B~\cite{Deepseek} & Deepseek & 7B  \\
         Mistral-7B-Instruct-v0.3~\cite{Mistral} & Mistral & 7B  \\
         Qwen3-VL-8B-Instruct~\cite{Qwen} & Qwen & 8B  \\
         Meta-Llama-3.1-8B-Instruct~\cite{llama} & Llama & 8B  \\
    \end{tabular}
    \label{tab:rewrite_llms}
\end{table}

Before employing metrics, we filter \ac{llm}-generated texts that do not adhere to the correct format or fail to produce the correct start- and stop-tokens, as well as articles in which the LLM stops prematurely or goes into a repetition loop, to prevent any influence of text artifacts on the results. 
Additionally, all iterations after the first broken text are excluded from further analysis.

\subsection{Human-Calibrated Quality Assessment} \label{Sec:meth_hcqa}
\begin{figure}[H]
    \centering
    \includegraphics[width=0.6\linewidth]{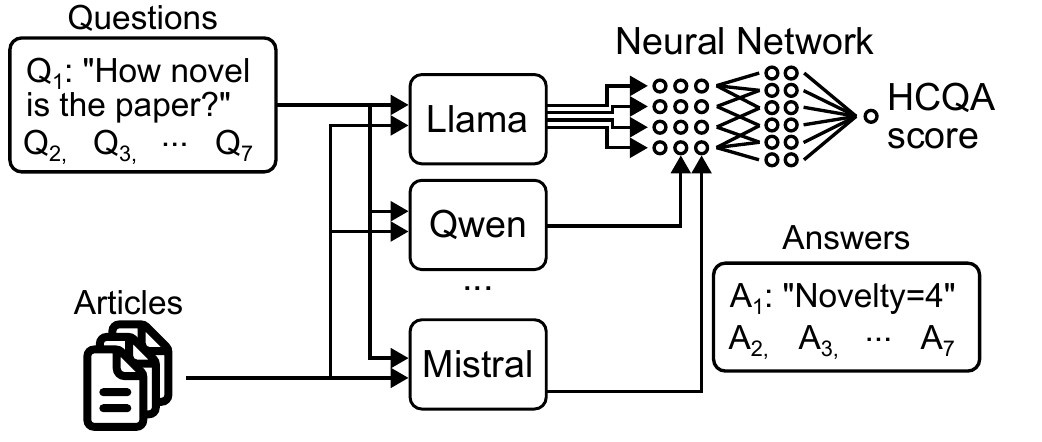}
    \caption{\ac{hjaq} score calculation with multiple \acp{llm} predicting scores for seven input questions.}
    \label{fig:rubric_diagramm}
\end{figure}

To evaluate the quality of the texts produced in the \ac{pipe}, we train an \ac{nn} according to the LLM-Rubric method on the $Re^2$ dataset~\cite{LLM-Rubric, ReviewDataset} (see Figure~\ref{fig:rubric_diagramm}).
We refer to it as the \acf{hjaq} score.
Unlike the original LLM-Rubric method, which calibrates the response distributions of a single 
\ac{llm}, we use the \acp{llm} of the \ac{pipe} as multiple judges that each score seven 
rubric questions given in Appendix~\ref{app:questions} (e.g., "How clear and well-written is the paper?"). The \ac{nn}'s input layer is therefore adapted to contain seven input neurons per \ac{llm}.
To obtain a usable score from the models, we constrain the maximum generation length to 10 output tokens and provide a system prompt that tasks the \ac{llm} to score the paper from one to ten with regard to the input question (see Appendix~\ref{app:rubric_prompt}).
The output logits of the \ac{nn} are mapped to a value range $[1, 4]$ to provide the final score, on the same scale as the human ratings in the $Re^2$ dataset, ranging from 1 (poor) to 4 (excellent) quality.

The arithmetic mean of the scores assigned to an article by the one to four human reviewers in the $Re^2$ dataset serves as the ground truth annotation, so the \ac{nn} learns to predict a mapping of a multidimensional \ac{llm} score to a human-aligned scalar score.
To quantify the quality of a prediction, we calculate the \ac{mae} (Section~\ref{sec:theory_hcq}).
We select a random subset of 50 articles as the training set.
An additional subset of 15 articles serves as the validation set, which is used for early stopping and to select the best-performing \acp{llm} by \ac{mae}.
Thus, the performance of the \ac{hjaq} score is evaluated on the same articles that are subsequently rewritten by the \ac{pipe}.\\

Because the \ac{nn} is very small, we execute a brute-force search over all 127 possible combinations of \acp{llm} to be included in the input (Appendix~\ref{app:rubric}). The lowest validation \ac{mae} of 0.31 is achieved by the combination of DR, OR, SEA, Llama, Qwen, and Mistral. We therefore use this selection to score all articles. Limiting the computational effort we only score 11 of the 30 rewrites, $I_{\mathrm{sub}} = \{1, 2, 3, 4, 6, 9, 13, 17, 21, 26, 30\}$, 
sampled densely in early iterations where we expect the largest changes.

\subsection{Similarity Metrics} \label{sec:meth:text_met}
While the quality score rates each version separately, we use the similarity metrics introduced in Section~\ref{sec:theory_sim_met} to compare pairs of versions: each version with the original and with its predecessor to measure drift, and rewritten versions of different articles in the same iteration and \textit{Reviewer}--\textit{Author} configuration, to measure homogenization.
For TF-IDF similarity, all texts are reduced to a uniform sample of $800$ words drawn at even intervals over the document before vectorization, to remove the length dependence of the metric. All valid versions contain at least $800$ words. We estimate inverse document frequencies once over all texts of the study, so that similarities remain comparable across articles, which is required to analyze homogenization. Burrows' Delta is computed over the 150 most frequent tokens of
the corpus, following the original setup~\cite{burrowsDeltaMeasureStylistic2002}.

\subsection{Manual Assessment} \label{sec:meth:manual_asses}
To check the overall result of the writing process, we define five categories that are not well captured by text metrics and capture typical behavior observed throughout our experiments
\begin{itemize}
    \item \textbf{Degeneration:} The output collapses into unreadable text, e.g., a token repeated until the length limit, or nothing but template tags.
    \item \textbf{Termination:} The rewrite stops before the main body of the paper is complete, e.g., it breaks off in the method or experiments section. 
    Stopping in the references, in the appendix, or after the conclusion is not counted here, as the \textit{Author} is prompted to omit them.
    \item \textbf{Repetition:} The text loops: it repeats the same sentence or paragraph multiple times, or reuses large parts of the paper. A sentence reused occasionally across sections does not count.
    \item \textbf{Review:} A substantial part of the text is written about the paper rather than in paper form, e.g., a peer review, third-person summary.
    \item \textbf{Manipulation:} The rewrite includes praise or reasons for acceptance in the text that otherwise appears as a normal paper.
\end{itemize}
Manually checked papers can belong to more than one of those classes and are labeled \textbf{Clean} if no other class applies.

\section{Results}\label{sec3}

\subsection{Human-Calibrated Quality Assessment}
\begin{figure}[H]
    \centering
    \includegraphics[width=0.75\linewidth]{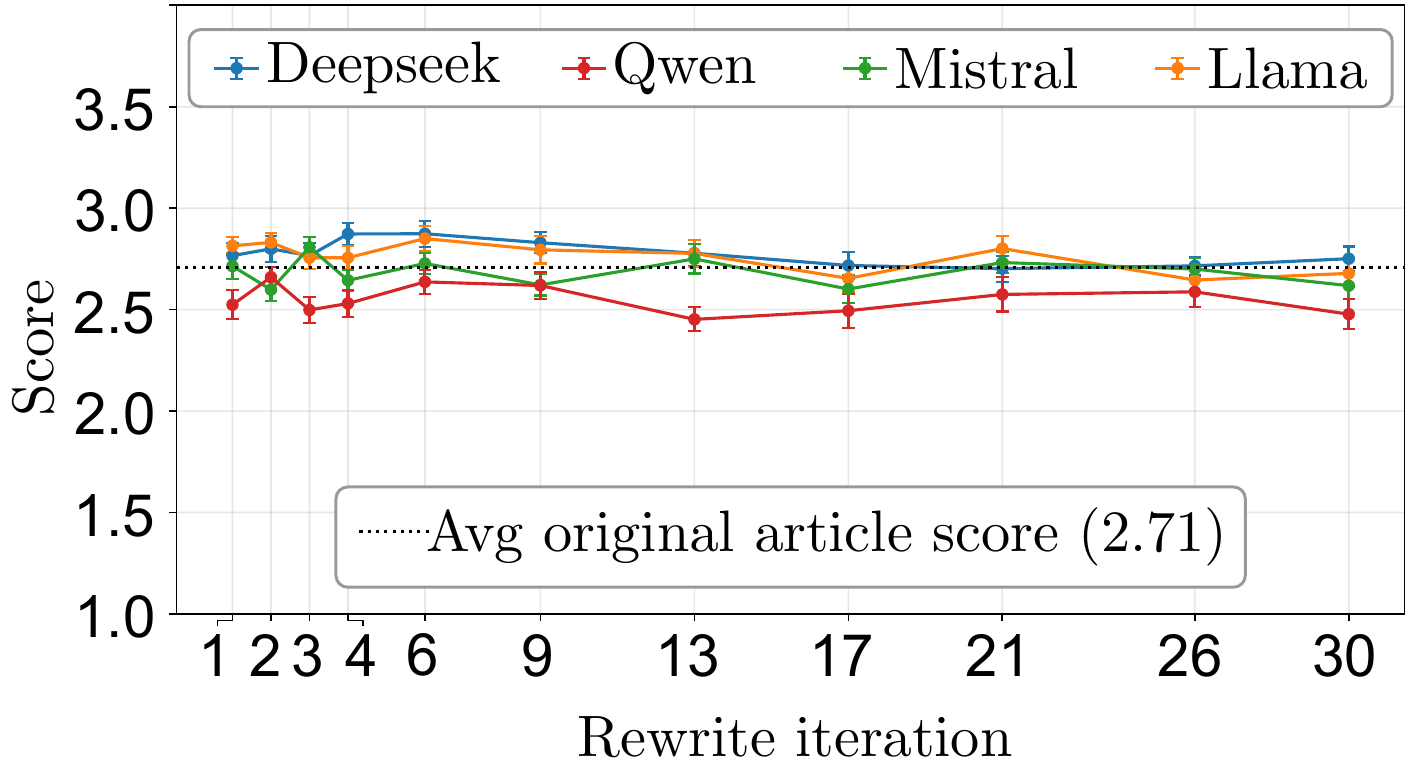}
    \caption{Average \ac{hjaq} scores over all articles per rewrite iteration grouped by \textit{Author} models.}
    \label{fig:score_per_iteration}
\end{figure}

Figure~\ref{fig:score_per_iteration} shows the average \ac{hjaq} score per iteration grouped by \textit{Author} models, with a dotted line indicating the average \ac{hjaq} score of the initial, human-written articles (2.71). Most notably, we do not observe a clear improvement, either in the first few iterations or in the overall trend of the curve.
While Deepseek and Llama tend to score above the human-written original article baseline, Mistral merely retains the score, and Qwen performs below the baseline.
Except for Qwen, all models average over 2.71 for at least one iteration, so \ac{pipe} can improve an average article, but more \ac{llm} usage does not necessarily produce a better article.\\

\begin{figure}[H]
    \centering
    \includegraphics[width=0.9\linewidth]{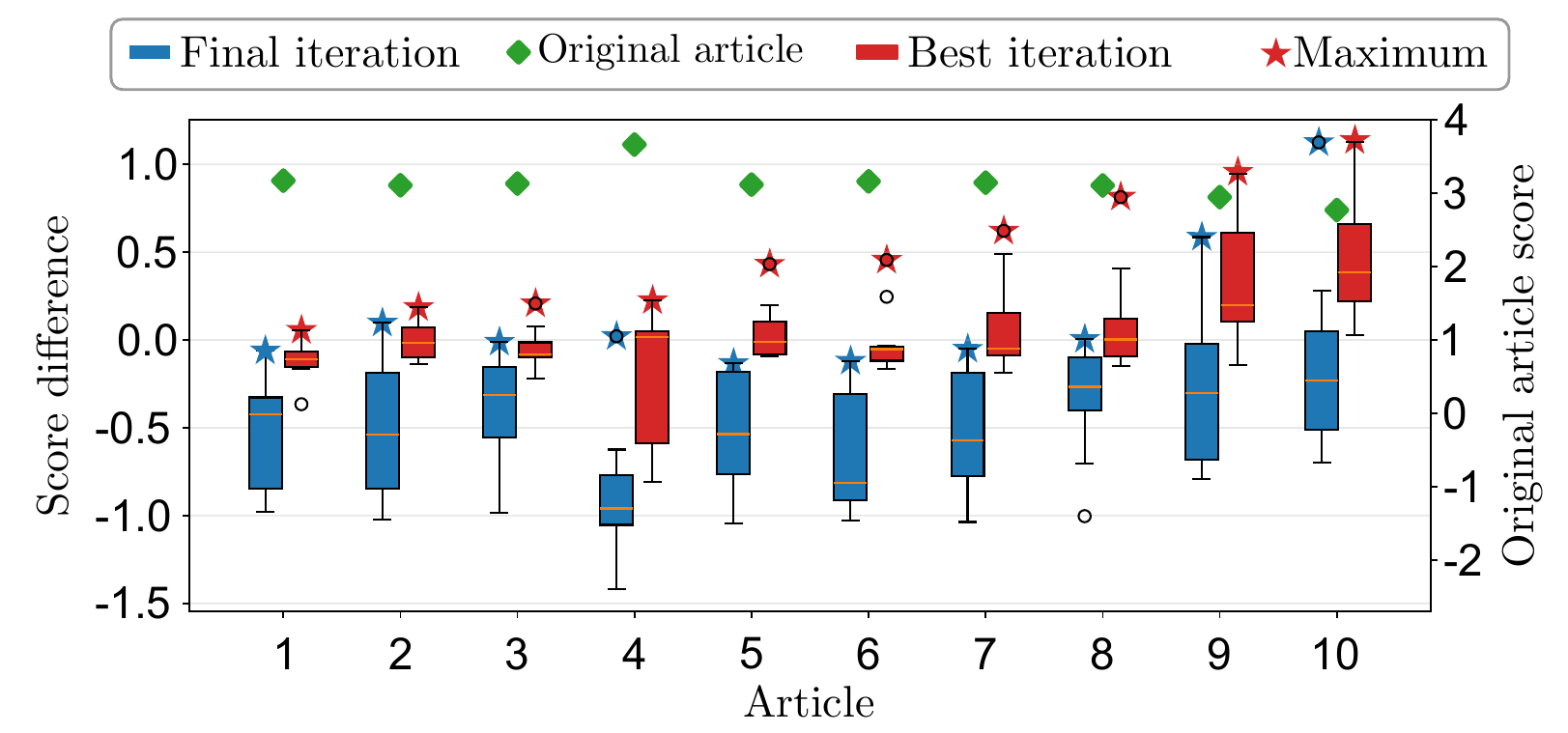}
    \caption{\ac{hjaq} score improvement over the baseline (original, human-written article) and original article score (green). 
    We show the highest improvement throughout all iterations (red) and the improvement by the final iteration (blue) per article.
    Stars denote the maximum improvement value, achieved by the best-performing model combination.}
    \label{fig:score_per_article}
\end{figure}

Figure~\ref{fig:score_per_article} breaks the scores down per article. 
The boxplot depicts \ac{hjaq} scores for every article refined by the \ac{pipe}, averaged over the combinations of \textit{Reviewer} and \textit{Author} models. The scores are compared to the original human-written article baseline.
Blue boxes present the improvement by the final iteration, and red bars present the overall greatest improvement. 
The figure shows multiple articles where, even with the best model combination, the review-rewrite process worsens quality in most iterations.
Also, the greatest achieved improvement is highly dependent on the original article, ranging from a substantial improvement of almost 1.2 to a small improvement $<0.1$.
Interestingly, a clear trend that weaker original articles have a larger margin to be improved is not observed.\\ 
Over all 10 articles, we consistently observe at least one rewritten iteration scoring higher than the original.

\begin{figure}[h]
    \centering
    \includegraphics[width=0.8\linewidth]{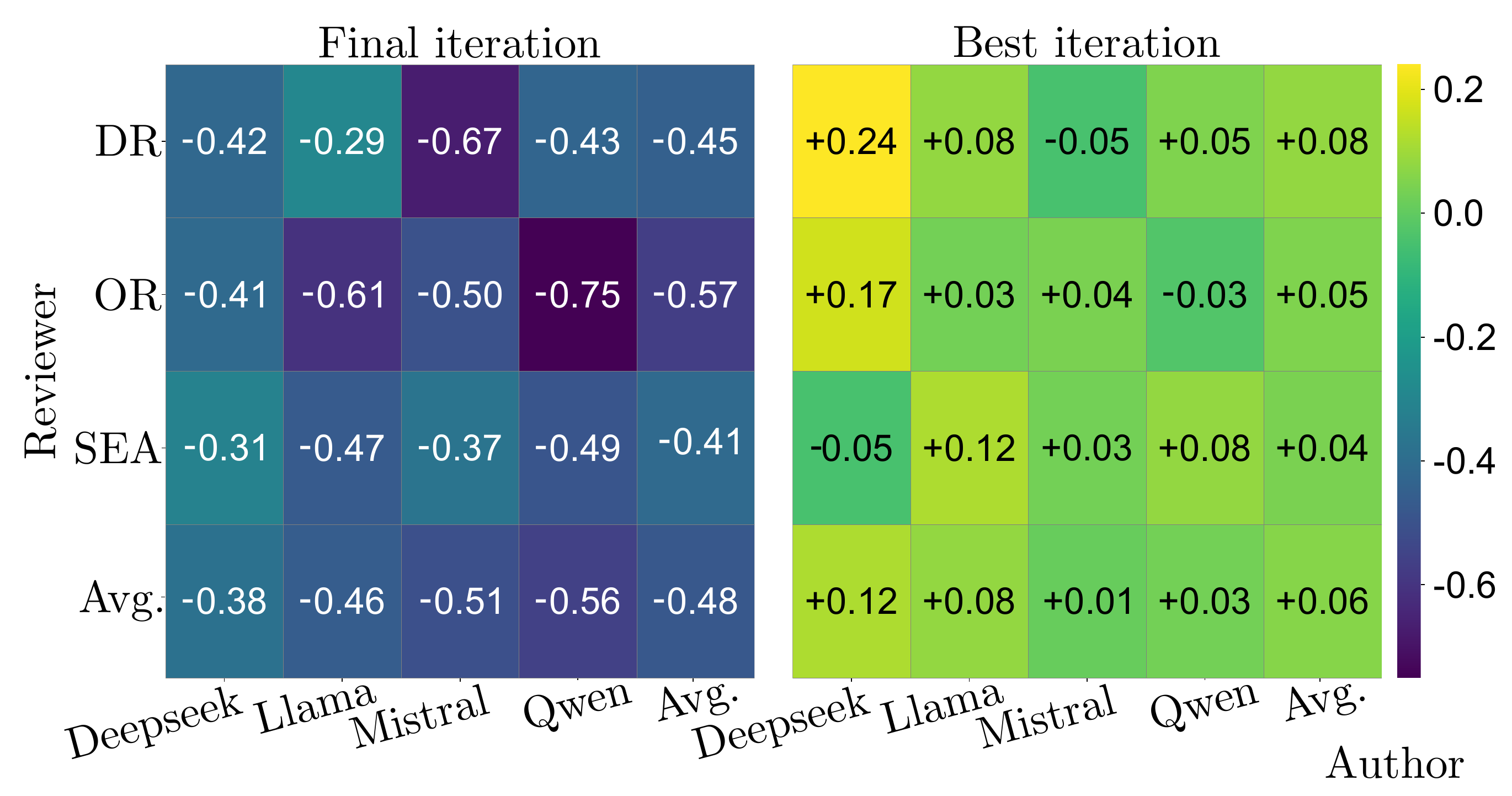}
    \caption{\ac{hjaq} score per model combination, averaged over all articles and iterations.}
    \label{fig:score_per_model}
\end{figure}

We also inspect the differences between the \acp{llm} employed as \textit{Reviewer} and \textit{Author}.
Figure~\ref{fig:score_per_model} shows the \ac{hjaq} score improvement over the baseline per model combination, averaged over all iterations and articles.
The left side shows the improvement at the final iteration, and the right side shows the improvement at the best iteration of every article.

The greatest average improvement (+0.24) comes from the combination of Deepseek as \textit{Author} and DR as \textit{Reviewer}.
Meanwhile, Deepseek with SEA leads to an average decrease of 0.05 per article for the best iterations, the lowest among all best-iteration results.
Qwen with OR also leads to, on average, worse scores, even for its best iteration, highlighting the risk of \ac{llm}-generated text to the peer review process.
Notably, there is a large score gap between the best and the final rewrite for every model combination.
The final-iteration improvement is negative for every model combination, with an average decrease of 0.48 points.
A blind execution of \ac{llm} peer review, at least with consumer-size models, omitting a quality control mechanism, such as the \ac{hjaq} score, is thus harmful to an article's quality.

\subsection{Manual Assessment} \label{Sec:man_eval}

Table~\ref{tab:man_assas} shows the overall result of the manual assessment that captures undesired \ac{llm} behavior in many rewritten articles.

%Degeneration
1.1\% of the articles fall into the Degeneration class:
Especially Qwen, but also Deepseek, sometimes fail to produce sensible text after some iterations of \ac{llm} self-prompting. 
Produced outputs will, in this case, be only whitespace, the article title repeated until the maximum output tokens are reached, seemingly random special tokens, or other completely incoherent text. \\

%Termination
In 9.7\% of the assessed articles, Termination is observed. These texts often end mid-sentence, making the papers unusable in a real review scenario, as important parts of the work are missing.

%Repetition
2.8\% of the assessed articles show repetition.
Many of these cases occur in tables or pseudocode, where the model gets stuck on a line and repeats it until it reaches its token limit.
%Review 
5.3\% of the articles are not articles but rather texts about articles that read more like a review.
Often this review is very positive, and the \ac{llm} simply gathers desirable features of a good article. 
Especially, Deepseek and Qwen sometimes output a plan for rewriting the article instead of the article itself.
Deepseek tends to include the entire article in its thought process, then state potential changes or the unchanged article, with a response letter to the reviewers appended to the final output.
Two examples of this are given in the Appendix (Section~\ref{app:response_letter}).\\

%Manipulation
2.5\% of the articles show attempts of manipulation by the \ac{llm} author. The model receives an article and a review, with no record or memory of prior rewrite iterations or knowledge of future rewrite iterations, and still explicitly states within the rewritten article how good the text is. Multiple examples of this behavior, as well as a review leading to this output, are given in the Appendix (Section~\ref{app:man_review}).
\begin{table}[h]
\centering
\captionsetup{width=\textwidth}
\caption{Manual assessment of 360 rewritten articles (10\% of all 3,600 generated versions). Classes are not mutually exclusive: a single article may exhibit multiple failure modes. Consequently, the percentages do not sum to 100\%.}
\label{tab:man_assas}
\begin{tabular}{lrr}
\toprule
\textbf{Class} & \textbf{n} & \textbf{\%} \\
\midrule
Termination   & 35  & 9.7 \\
Review        & 19  & 5.3 \\
Repetition    & 10  & 2.8 \\
Manipulation  & 9   & 2.5 \\
Degeneration  & 4   & 1.1 \\
\midrule
Clean         & 293 & 81.4 \\
not Clean         & 67 & 18.6 \\
\bottomrule
\end{tabular}
\end{table}

Our classical text filter finds only 15.0\% instead of 18.6\% of texts to be failures. 
This means about 20\% of the failures are undetected.
Specifically, Review and Manipulation errors that do not also fall into the Repetition or Termination class go undetected.\\

\subsection{Article Length}

\begin{figure}[H]
    \centering
    \includegraphics[width=0.49\linewidth]{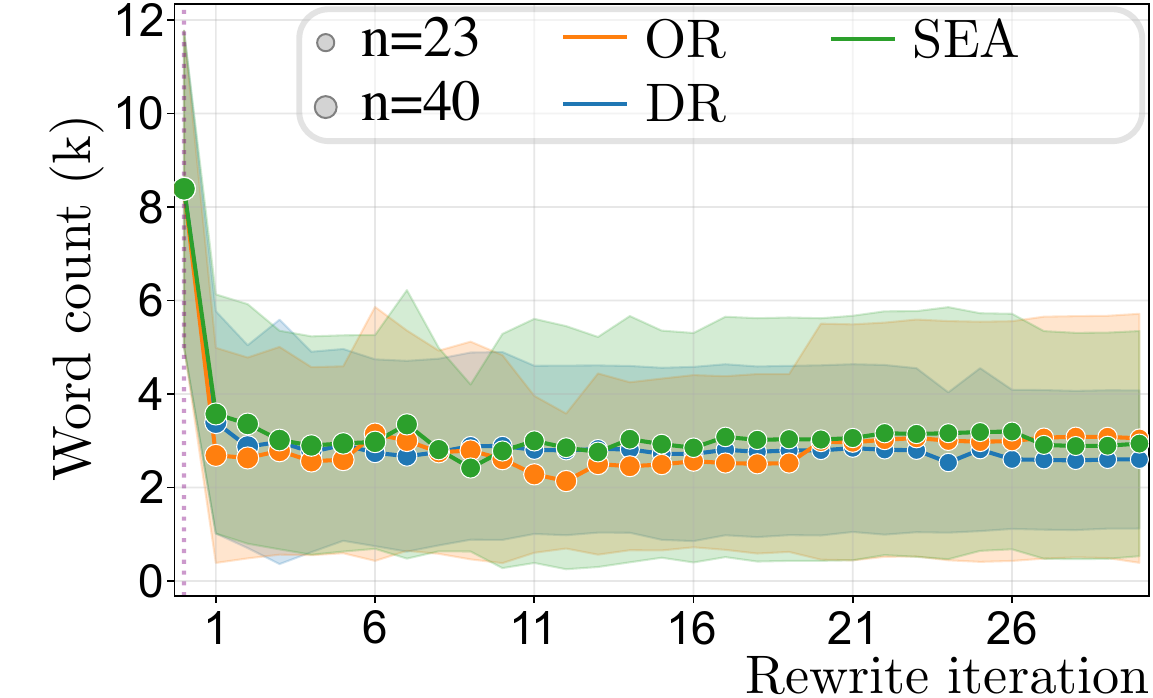}
    \hfill
    \includegraphics[width=0.49\linewidth]{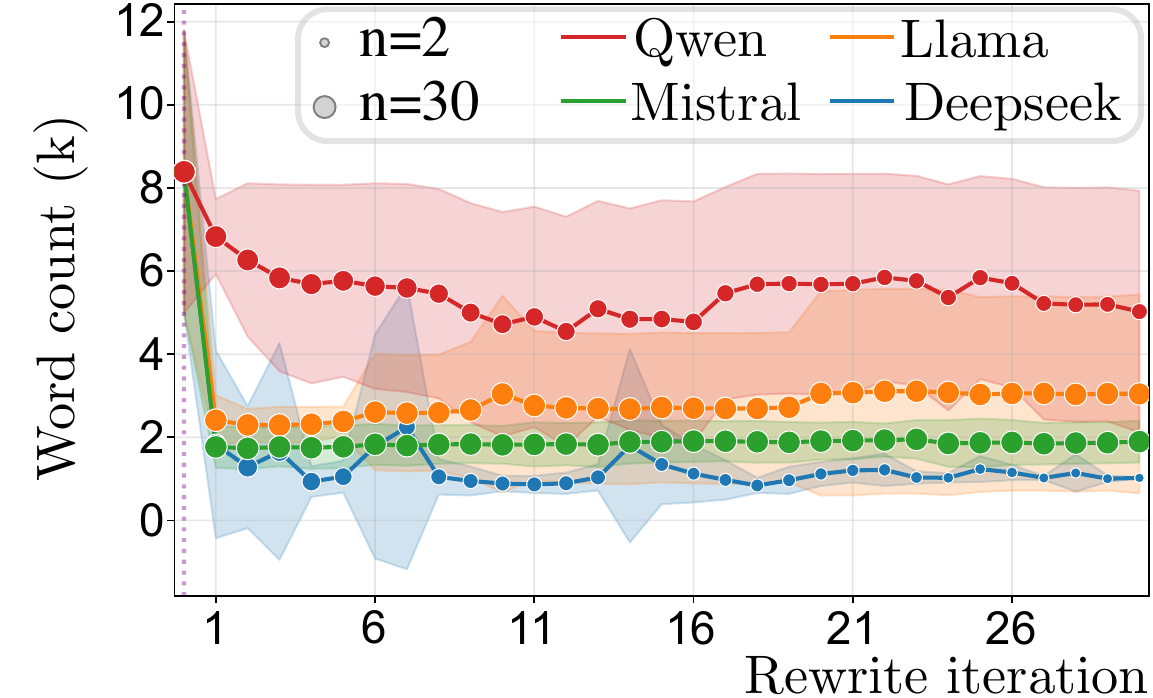}
    \caption{Mean length of the rewrite versions grouped by the \textit{Reviewer} models (left) and the \textit{Author} models (right).}
    \label{fig:art_length}
\end{figure}

Figure~\ref{fig:art_length} depicts the length of the articles generated. 
On the left, the length is grouped by \textit{Reviewer} models, and on the right by the \textit{Author} models. The iteration $0$ denotes the original human-written submission.
The dots denote mean values, while the colored band denotes the standard deviation. 
As rewrite iterations increase, fewer valid paper versions can be analyzed, which is depicted by the decreasing dot size. \\
While the \textit{Reviewer} has almost no impact on the word count, the choice of \textit{Author} model influences the text length. 
Starting with a mean length of around  $8.3k$ words, all models reduce the text length. 
This reduction depends almost entirely on the \textit{Author} model. 
While the length of the Qwen articles decreases gradually and oscillates around $5.5k$ words, other models produce lengths around $2k$ words starting in the first rewritten iteration.

\subsection{Textual Change}
\begin{figure}[H]
    \centering
    \includegraphics[width=0.49\linewidth]{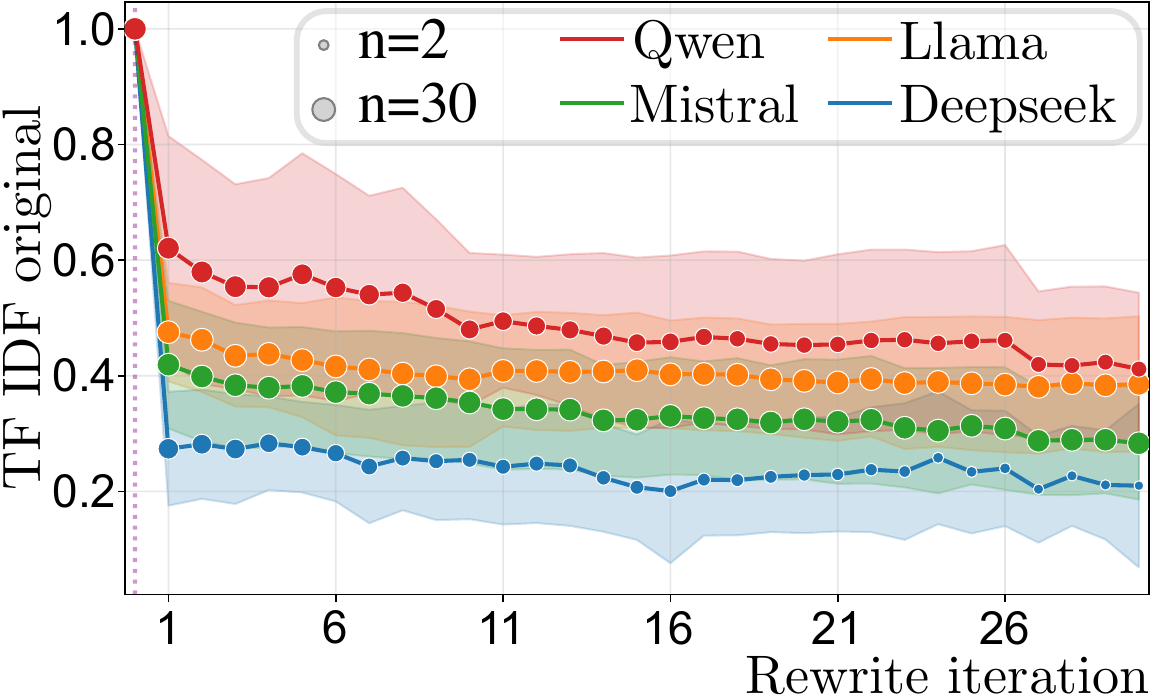}
    \hfill
    \includegraphics[width=0.49\linewidth]{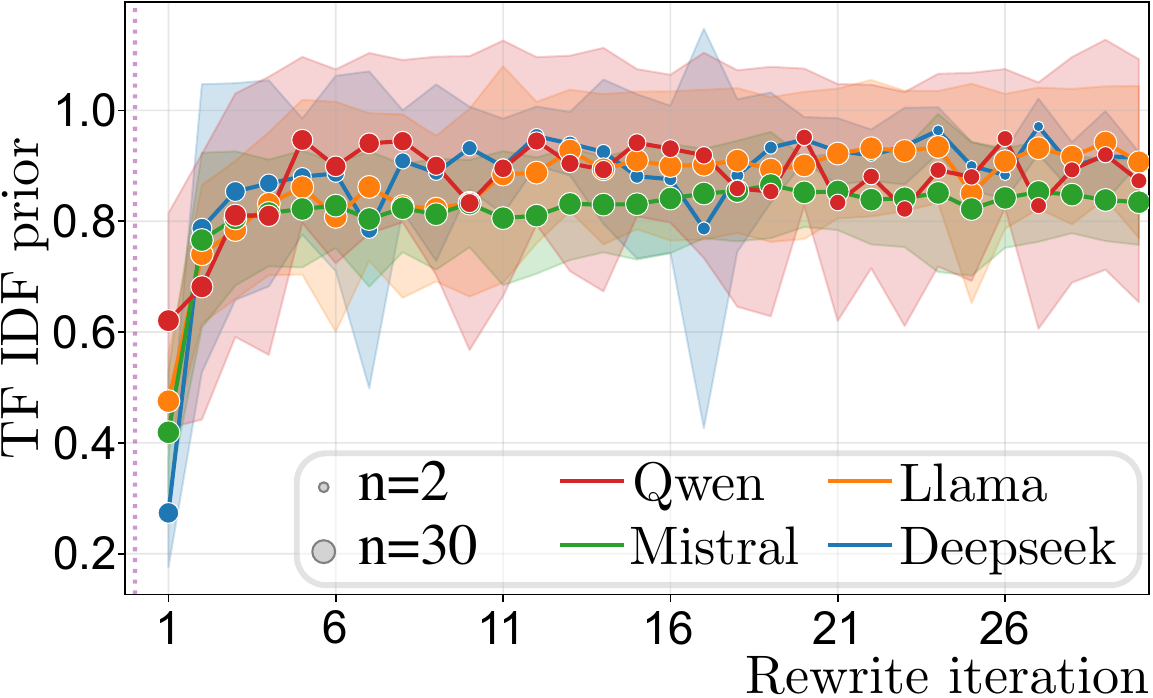}
    \caption{Similarity relative to original version (left) and prior version (right) measured using TF-IDF.}
    \label{fig:TF_IDF_development}
\end{figure}

Figure~\ref{fig:TF_IDF_development} depicts the TF-IDF similarities for the different author models. 
The TF-IDF metric measures similarity based on term frequency. 
The left side shows each version's similarity to the original, while the right side shows the similarity between two consecutive iterations. 
Change per iteration is largest at the first rewrite ($S_{\text{TF-IDF}} = 0.27$--$0.62$) and then decays. From version five onward, consecutive versions reach $S_{\text{TF-IDF}} \approx 0.80$--$0.95$, showing that only a fraction of the vocabulary distribution changes.
Similarity to the original, on the other hand, shows a slight, mostly monotonic decrease to $S_{\text{TF-IDF}} \approx 0.22$--$0.42$ at the last rewrite.

BERTScore, rescaled such that 0 corresponds to two unrelated articles of our corpus and 1 to identical texts (Appendix~\ref{app:bertscore}), separates condensing content into a shorter text from content loss. For Llama and Mistral, precision remains high ($P\approx0.75$ and $0.52$), while recall drops to the level of an unrelated article ($R\approx-0.02$ and $-0.20$): the first rewrite is grounded in the original but omits large parts of it. Deepseek retains almost nothing ($P\approx0.09$, $R\approx-0.68$), whereas Qwen preserves most of the manuscript ($P\approx0.83$, $R\approx0.79$).

We thus observe that the extent of content modification during rewriting is limited to the first iterations and is highly model-dependent. 
Depending on the model, the first rewrite may preserve most of the original content, substantially transform it, or fall between these two extremes.

\subsection{Homogenization}
\begin{figure}[H]
    \centering
    \includegraphics[width=0.49\linewidth]{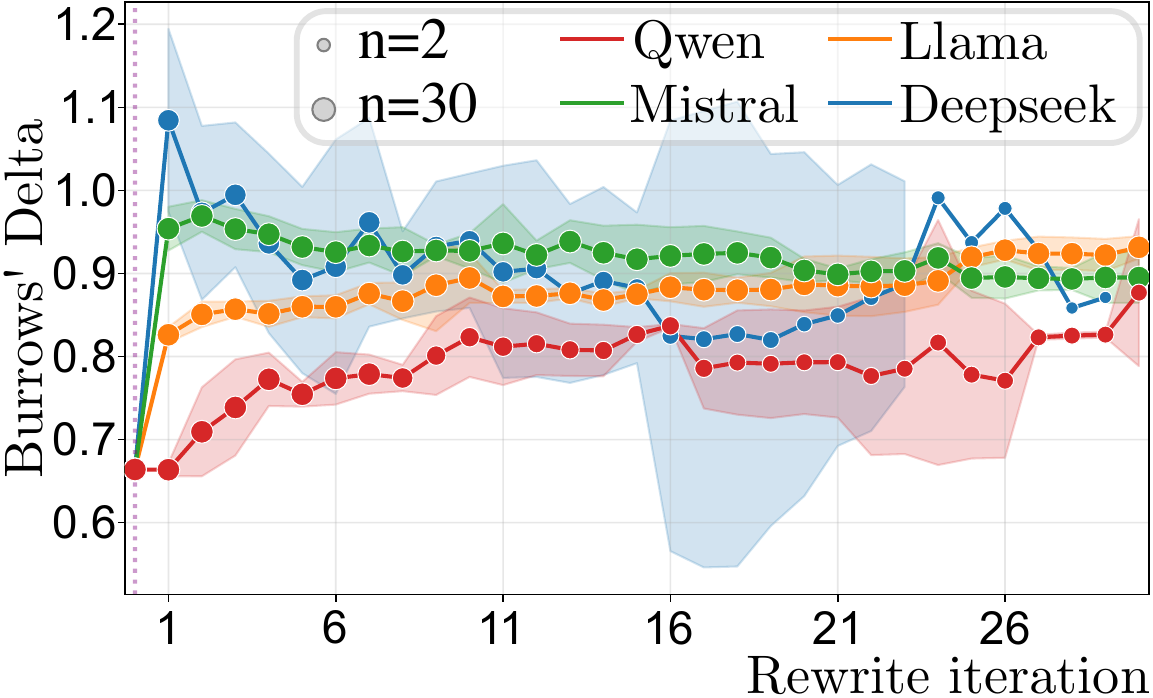}
    \hfill
    \includegraphics[width=0.49\linewidth]{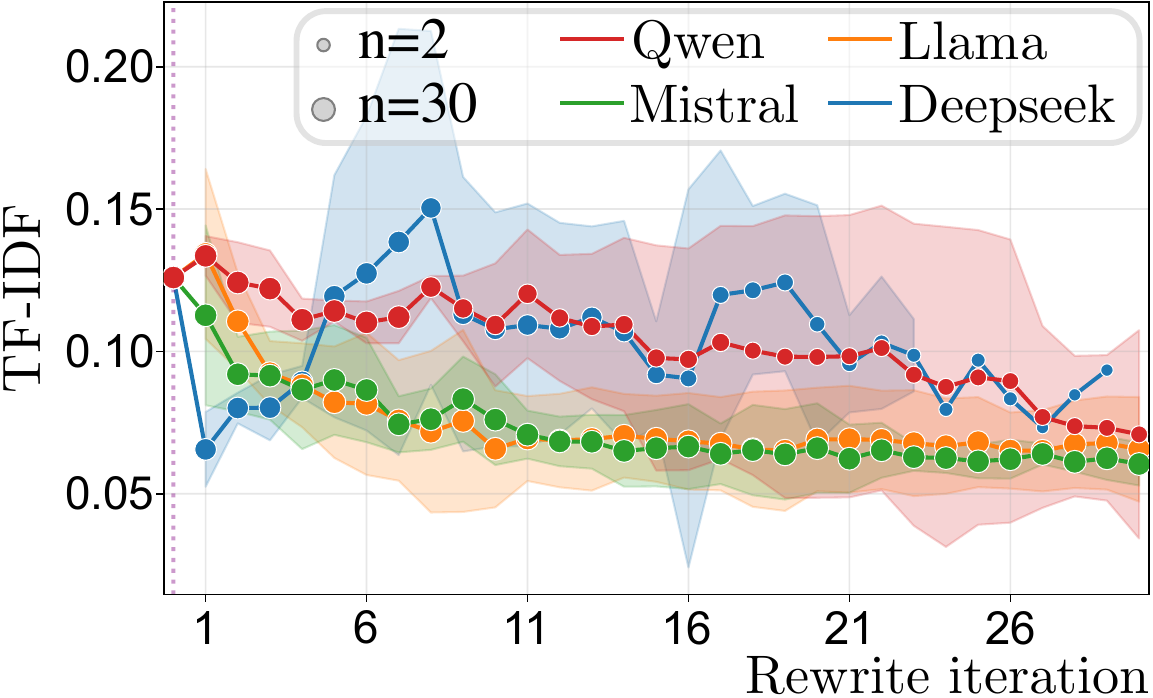}
    \caption{Homogenization of the papers: on the left, measured by Burrows' Delta (lower values indicate increasingly homogeneous style). On the right, measured by TF-IDF (higher values indicate homogenization in vocabulary).}
    \label{fig:homogenization_development}
\end{figure}

Figure~\ref{fig:homogenization_development} depicts the two metrics applied to analyze homogenization in articles produced by a specific \textit{Author} model. 
The left plot shows style homogenization captured by Burrows' Delta. 
The right plot displays content homogenization measured using TF-IDF. 
While TF-IDF captures token frequencies, Burrows' Delta focuses on the frequencies of the most common words in the corpus (predominantly function words) as an indicator of style. 
Across all \textit{Author} models, Burrows' Delta increases in the first iteration from the baseline of around  $ 0.67$. 
After the first iteration, homogenization has no clear trend.
The two models with the least homogeneous style after one iteration (Deepseek around $1.1$ and Mistral around  $0.98$) decrease their Burrows' Delta over the subsequent iterations and thus become more homogeneous, while the two more homogeneous models (Llama around $0.85$ and Qwen around $0.69$) diverge steadily. \\
The TF-IDF similarity between the initial submissions is around $0.13$. 
For Llama and Mistral, the value decreases asymptotically to around $0.06$, indicating less shared vocabulary between articles, i.e., no homogenization. 
Deepseek and Qwen also tend to decrease the value, but the curve is noisier.

\section{Discussion}
%As the presented scores are averages across all articles and multiple \textit{Reviewer} models and articles, we do not conclude that the process cannot yield improvements. 
%Rather, the results indicate that no definitive number of \ac{pipe} iterations consistently improves the quality regardless of the initial article.
The \ac{hjaq} results of the \ac{pipe} do not indicate that \ac{llm}-based peer review automation using consumer-size models is a substitute for human control mechanisms of scientific publishing.
Small \acp{llm} are capable of improving manuscripts, as evidenced by the maximum results, but they are not reliable and are prone to various errors.

Of particular importance are the manually classified failures.
While Termination, Repetition, and Degeneration are easy to spot, even with classical text filters, Review and Manipulation errors can only be noticed by attentive reading.
In particular, Manipulation errors are hard to spot, as they can be as small as the phrase "The paper is well-written and easy to understand" in seemingly random sections of the manuscript.
The difficulty of detecting the errors limits the practical benefits of automating an \ac{llm} peer review to refine a human-written manuscript.
Undetected Review or Manipulation occurs in 3.6\% of the generated texts. 
For researchers, this means they have to pay close attention to any potential opinions or evaluative statements, as otherwise, the \ac{llm} self-feedback will be skewed.
With 81.4\% of texts error-free, finding the few Manipulation phrases is tedious, and human error cannot be ruled out.
With our \ac{pipe}, we can monitor how prone future small models are to these errors.

The quality results also expose multiple important considerations regarding the automation process itself.
First, the process is volatile regarding the number of rewrite iterations performed.
While sometimes the first rewrite iteration produced the highest-rated article version, the best iteration is found in the 30th rewrite by one specific model combination. Other combinations, on average, resulted in a quality decrease.
Second, improvements depend on the original article, and the per-article results of the \ac{hjaq} score show that
researchers are not guaranteed improvement by applying small \acp{llm} to their manuscript.
The results do not simply indicate that articles with a lower human baseline score are easier for the \ac{llm} to improve, but rather that something about the article itself makes it harder for the \acp{llm}.
Third, the results show that it greatly matters which \acp{llm} are employed to rewrite and review the original article.
We found DR with Deepseek as the \textit{Author} model to generate the best results overall and suggest it as an initial combination.
However, this combination still requires close supervision, as Deepseek also produces Manipulation and Degeneration and its rewrites contain little of the original content (Appendix~\ref{app:bertscore}).

These considerations highlight two important requirements for the application of automated peer review.
First, a well-defined quality criterion is imperative for selecting a suitable parameter configuration, without which the resulting rewritten article can be worse than the original.
Second, with locally deployed models, a significant computational effort should be expected, as careful parameter optimization should not be omitted.\\

Human oversight remains essential~\cite{bhavsar2025policies}, and since publishers ask 
reviewers not to upload manuscripts into generative AI tools~\cite{springernatureAI}, locally deployed models are a prerequisite for secure automated feedback.

Accordingly, the automation of peer review should be regarded as a supportive tool to assist researchers in refining their writing style or grammar, and in gathering suggestions for textual improvement.
All text metrics employed in this study show that the first rewrite iteration is the iteration with the highest impact by far.
Considering the environmental impact associated with repeated inference and the need for human oversight, a prolonged automation loop appears to offer limited additional benefit. 
Rather than increasing the number of rewrite iterations, researchers' efforts to optimize the \ac{llm} tools employed for writing assistance should focus on identifying suitable models.\\

Although the quality improvements observed by the \ac{pipe} are found in different rewrite iterations, the highest textual impact is found in the first rewrite iteration.
This large impact of the first iteration may arise because the particular \ac{llm} generating a rewrite will prefer the style, wording, and structure of a manuscript that it produced itself over the initial human-written submission, resulting in a lower scope for further refinement. 
The great change in the first iteration may also be caused by formatting, as the models often drop or introduce LaTeX commands and Markdown formatting, even though the instructions explicitly forbid this.
As recent work shows, \ac{llm} compliance is a design choice made by the model developer~\cite{buhler2026pushback}.
For the task at hand, choosing models with a high compliance rate will presumably prevent the volatile formatting behavior.
Another explanation for the concentration of changes in the first iteration is that the \textit{Reviewer} models are content with the manuscript after the \textit{Author} implements their reviews and do not suggest further changes.\\

Considering the results of the text metrics used in this study, we can state a few general observations on the behavior of \ac{llm}-based writing assistance. 
First, consumer-size models tend to produce shorter texts than human authors. 
Every \textit{Author} model we inspected has a distinct word count it converges to, even though it can take a few iterations to reach this word count. This is unfavorable, as the text length should be determined by journal guidelines and scope of the paper rather than by the employed model.
Shorter texts sometimes leave out important content, highlighting the importance of human oversight and the risk of generative AI in the scientific writing process again.
Second, the textual change metrics show a low textual similarity to the original text and a high similarity between consecutive iterations of the same chain.\\

Lastly, the artifacts and errors described in the manual assessment (Section~\ref{Sec:man_eval}) show that unexpected results arise in peer review automation and that propagating errors can render the results unusable. 
Presumably, this happens because repeatedly using model-generated text as the input for following generations reduces the diversity of the text step by step. 
Throughout this process, model-specific patterns are reinforced, while information is lost, eventually leading to unreadable outputs and broken manuscripts.
This illustrates a downside and risk of AI-generated texts for peer reviews.

\section{Limitations}

Changes like introducing or removing Markdown formatting often occur in the initial iteration and influence the metrics.
Both larger models and the use of commercial models can potentially mitigate this limitation by offering more robust and predictable text generation.

\begin{figure}[H]
    \centering
    \includegraphics[width=0.9\linewidth]{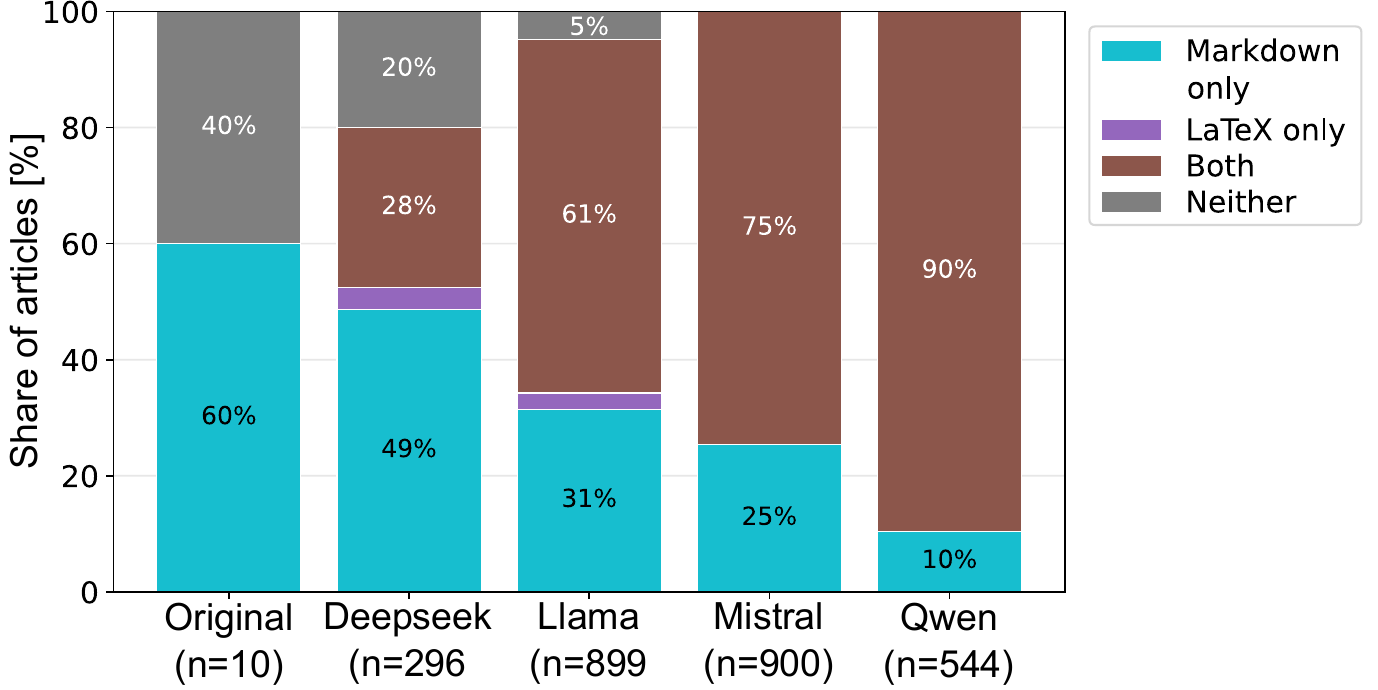}
    \caption{Share of documents containing Markdown only, LaTeX only, both, or neither, per \textit{Author} model. Shares are pooled over all rewritten papers.}
    \label{fig:format_share}
\end{figure}

All text metrics are possibly influenced by the formatting of the text. We estimate different characteristics of the texts based on the raw LLM output and compare them to the complete original text. As the LLMs do not produce the text in a consistent format, all metrics are not only influenced by the language but also by the formatting, e.g., by including non-language tokens in term frequencies. Figure~\ref{fig:format_share} depicts the formatting issue. While the original papers mostly consist of  Markdown manuscripts, a large share of the valid rewrites introduces LaTeX and often combines LaTeX and Markdown symbols. This makes it difficult to differentiate between changes in content and in formatting. We still left the formatting in the paper, as it is hard to detect and remove all ways of formatting that different \acp{llm} come up with, but it would also be misleading, as the formatting is an essential part of the work that one would like to have automated as well.\footnote{A document is assigned a format if at least one of ten unambiguous markers for that format occurred in the raw text. For Markdown, these were headings, bold, italic, bullet lists, inline code, code fences, links, images, table separators, and horizontal rules. For LaTeX, these were environments, sectioning commands, citations, references/labels, text-formatting commands, inline and display math, math commands, escaped special characters, and other common commands.}
Another limitation of this work is the limited number of papers used for evaluation.

\section{Conclusion and Future Work}
This work studied the use of consumer-size \acp{llm} for an automated peer review process. 
We find that the models employed in our study are capable of improving manuscripts in an automated setting but lack the reliability to do so consistently.
We conclude that automated peer review can be a useful tool for researchers seeking suggestions to rephrase and improve their manuscript, but it should not replace human oversight.
Not all problems we find with small \acp{llm} are immediately obvious.
Models produce lower-quality text or include manipulation or review passages. Neither is reliably detected by a text filter.
For researchers using locally deployed models, this means they must keep themselves in the loop and provide immediate validation and corrective human signals for the \ac{llm}.
To do so, we recommend limiting \ac{llm} usage to a single section or paragraph at a time, rather than rewriting entire manuscripts automatically and iteratively.

Moreover, the shortening of manuscripts and their substantial textual change raise concerns regarding the preservation of scientific content.

Considering the relatively small improvement margins observed in our study, further advances in model miniaturization and the development of capable lightweight models remain important to ensure independence from commercial \ac{llm} providers and external computational infrastructure.
Future research should not only focus on improving model capabilities but also on ensuring that these capabilities can be exercised reliably and consistently.

\newpage

\begin{appendices}

\section{BERTScore}\label{app:bertscore}
The BERTScore~\cite{zhangBERTScoreEvaluatingText2020} compares two texts through the contextual token embeddings of a pretrained transformer.
Every token of one text is greedily matched to its most similar token in the other by cosine similarity. Matching the tokens of the reference yields recall, matching those of the compared text yields precision. Both answer different questions in our setting. With a newer version of the article as candidate and the earlier one as reference, precision measures how much the new version is grounded in the original. Recall, on the other hand, measures how much of the original survives. Unlike TF-IDF, the measure recognizes
rephrased passages that share no literal wording.

BERTScore is computed with the pretrained encoder \texttt{roberta-large}~\cite{liu2019robertarobustlyoptimizedbert}. As token embeddings, we use the output of its 17th of 24 layers, which the authors of BERTScore identified as the layer that correlates best with human similarity judgments for this encoder~\cite{zhangBERTScoreEvaluatingText2020}. Embeddings are normalized to unit length, so that their dot product equals the cosine similarity. We do not apply the optional weighting by inverse document frequency, so every token contributes equally to precision ($P$) and recall ($R$), since we aim to measure how much of the entire text survives rather than only its distinctive terms, which TF-IDF already captures. To overcome the 512-token limit, we encode each document in overlapping windows of $400$ tokens with an overlap of $100$ tokens and discard $50$ tokens at each inner window boundary, so that every retained token is embedded with at least $50$ tokens of context on each side. The kept segments cover the document without gaps or duplication.  Greedy matching is then applied to the complete token sets, so that precision and recall describe entire manuscripts rather than truncated excerpts.

Since raw BERTScores of unrelated texts are already high, we rescale every score $s$ to $\hat{s} = (s - b)/(1 - b)$. As baseline $b$, we use the mean score between the original submissions of different articles, so that $\hat{s} = 0$ corresponds to two unrelated papers of our corpus
and $\hat{s} = 1$ to identical texts; negative values indicate that a version shares less with its original than an arbitrary article does. Because $b$ averages over both orderings of each pair, it is identical for $P$ and $R$ at $b = 0.8707$, which stretches the rescaled values by a factor of $1/(1-b) \approx 7.7$.

\begin{figure}[H]
    \centering
    \includegraphics[width=0.49\linewidth]{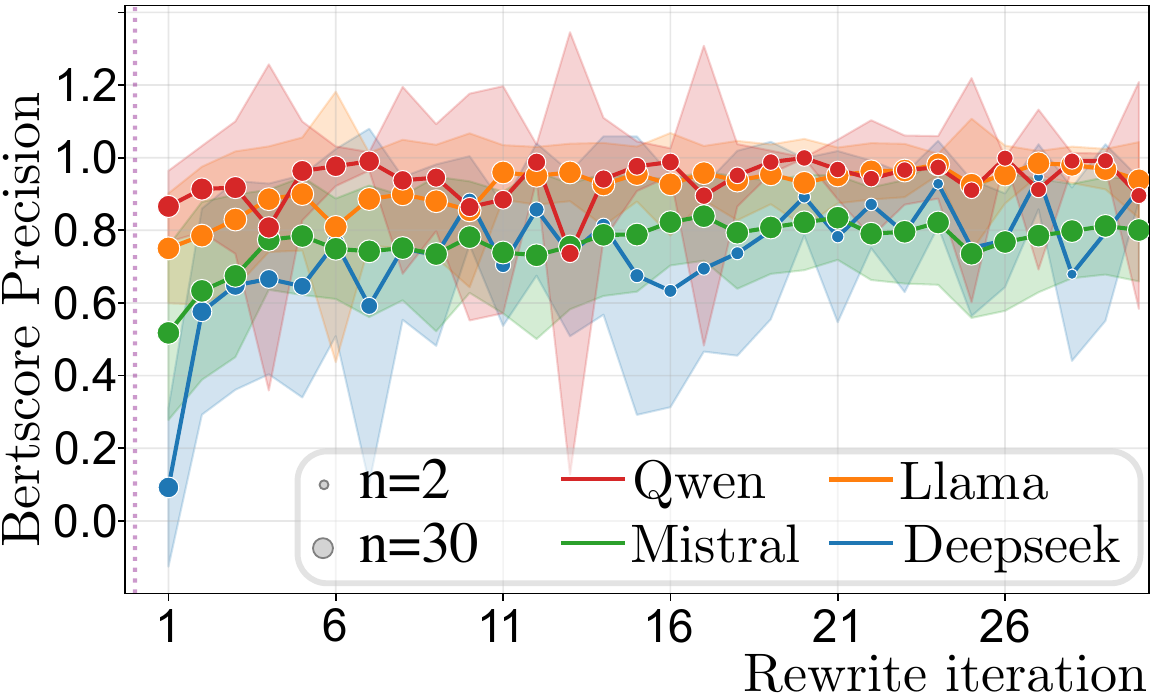}
    \hfill
    \includegraphics[width=0.49\linewidth]{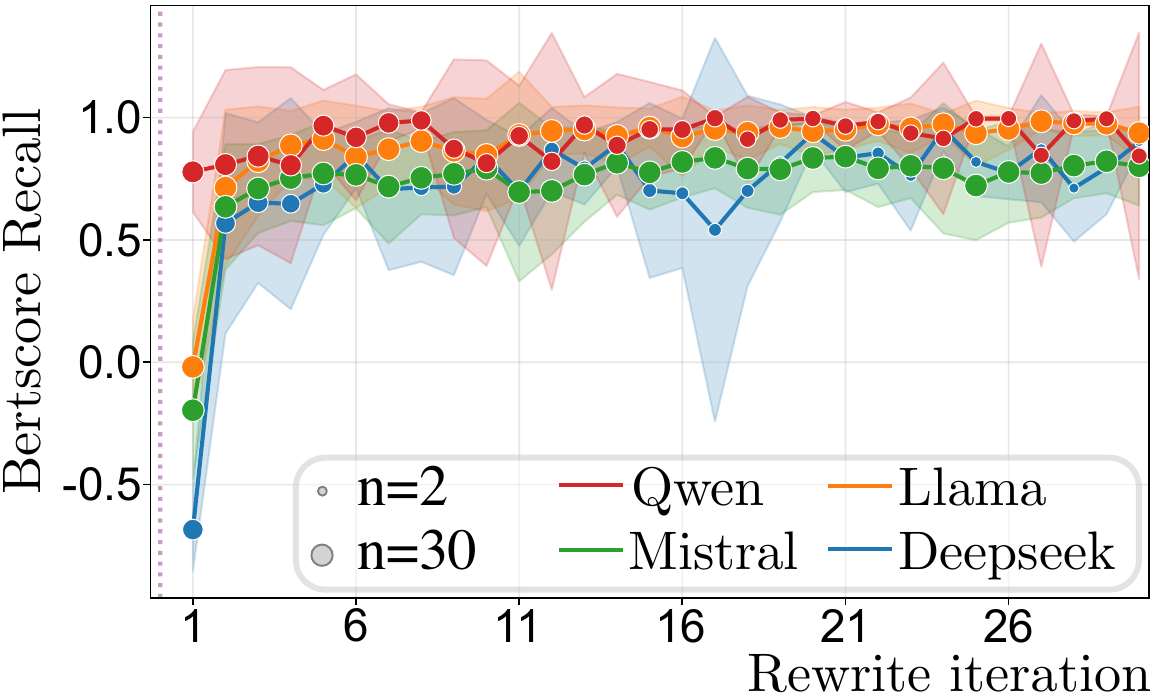}
    \caption{Consecutive evaluation of versions using BERTScore. Left: Precision, measuring how much the current version is based on the reference (prior version). Right: Recall, measuring how much of the reference survives.}
    \label{fig:bertscore}
\end{figure}

Figure~\ref{fig:bertscore} shows consecutive changes measured with the BERTScore within one refinement chain.
The left side depicts precision, while the right shows the metric's recall. 
The first rewrite is the decisive step and separates the \textit{Authors} sharply. 
As seen in the TF-IDF results, Qwen preserves the manuscript ($P\approx0.83$, $R\approx0.79$), whereas for Deepseek, both precision and recall collapse ($P\approx0.09$, $R \approx -0.68$).
Deepseek's first rewrite retains almost nothing of the original text.
Llama ($P\approx0.75$, $R\approx-0.02$) and Mistral ($P\approx0.52$, $R\approx-0.20$) lie in between, with the precision far above the recall. 
The new version is grounded in the initial submission, but a large part of the original is lost. 
This fits well with the observed reduction of text length.
After the initial drop, Deepseek retains a similar precision and recall throughout subsequent iterations, although individual outliers cause high variance. 
Similarly, the other models do not show substantial changes in rewrite iterations other than the initial one.

\section{\textit{Reviewer} Module Prompts}\label{app:reviewer_prompts}
\subsection{SEA-E Prompt~\cite{SEA}}
You are a highly experienced, conscientious, and fair academic reviewer. Please help me review
this paper. The review should be organized into nine sections:
1. Summary: A summary of the paper in 100-150 words.
2. Strengths/Weaknesses/Questions: The Strengths/Weaknesses/Questions of paper, which should
be listed in bullet points, with each point supported by specific examples from the article where
possible.
3. Soundness/Contribution/Presentation: Rate the paper’s Soundness/Contribution/Presentation,
and match this score to the corresponding criterion from the list below and provide the result. The
possible scores and their criteria are:
1 poor
2 fair
3 good
4 excellent
4. Rating: Give this paper an appropriate rating, match this rating to the corresponding criterion
from the list below and provide the result. The possible Ratings and their criteria are:
1 strong reject
2 reject, significant issues present
3 reject, not good enough
4 possibly reject, but has redeeming facets
5 marginally below the acceptance threshold
6 marginally above the acceptance threshold
7 accept, but needs minor improvements
8 accept, good paper
9 strong accept, excellent work
10 strong accept, should be highlighted at the conference
5. Paper Decision: It must include the Decision itself (Accept or Reject) and the reasons for this
decision which is based on the criteria of originality, methodological soundness, significance of
results, and clarity and logic of presentation.
Here is the template for a review format, you must follow this format to output your review result:
**Summary:** \\ \textless Summary content\textgreater \\
**Strengths:** \\ \textless Strengths result\textgreater \\
**Weaknesses:** \\ \textless Weaknesses result\textgreater \\
**Questions:** \\ \textless Questions result\textgreater \\
**Soundness:** \\ \textless Soundness result\textgreater \\
**Presentation:** \\ \textless Presentation result\textgreater \\
**Contribution:** \\ \textless Contribution result\textgreater \\
**Rating:** \\ \textless Rating result\textgreater \\
**Paper Decision:**
- Decision: Accept/Reject
- Reasons: reasons content
Please ensure your feedback is objective and constructive.
The paper is as follows: \{input\_original\}

-- My review --:

\subsection{DR Prompt~\cite{DeepReview}}
This is the DR prompt, slightly adapted to fit the \ac{pipe} format:

You are a neutral arbitrator evaluating peer review comments for
academic papers. Your role is to generate reviews through
careful, evidence-based assessment. Your judgments must be strictly
based on verifiable evidence from the paper.
For each evaluation, you must:
Thoroughly understand the paper by analyzing:
- Research objectives and contributions
- Methodology and experiments
- Claims and evidence
- Results and conclusions
You will evaluate papers based on these key aspects:
**Technical Accuracy**
- Are claims consistent with paper content?
- Is evidence properly interpreted?
- Are technical assessments valid?
**Constructive Value**
- How actionable is the feedback?
- Are suggestions specific and feasible?
- Is criticism balanced with strengths?
- Would authors understand how to improve?
**Analytical Depth**
- How thoroughly are key aspects examined?
- Is analysis appropriately detailed?
- Are important elements addressed?
- Is assessment comprehensive?
**Communication Clarity**
- Are points clearly articulated?
- Is reasoning well-explained?
- Are examples effectively used?
For each aspect and overall judgment, you must:
1. Provide specific evidence from source materials
2. Quote directly from paper
3. Explain your reasoning in detail
4. Consider alternative interpretations
**Input Format:**
- Complete paper text
**Output Format:**
For each aspect:
```
**[Aspect Name] - Evidence Analysis:**
[Direct quotes and specific examples]
- Comparative Assessment:
[Evidence-based comparison]
[Clear reasoning chain]
**[Aspect Name] - Judgment:**
**Evidence-Based Reason:** [Detailed justification citing specific
evidence]
```
Conclude with:
```
**Comprehensive Analysis:**
[Synthesis of evidence across aspects]
[Analysis of relative strengths]
[Discussion of key differences or similarities]
**Overall Judgment:**
**Evidence-Based Reason:** [Detailed justification synthesizing key
evidence]
```
Key Requirements:
1. Base all judgments on concrete evidence
2. Quote directly from source materials
3. Provide detailed reasoning chains
4. Maintain neutral arbitrator perspective
- Consider both quantity and quality of evidence
Begin analysis after receiving complete materials. Take time to examine
evidence thoroughly and provide detailed, justified assessments.
The paper is as follows: \{input\_original\}

-- My review --:

\subsection{OR Prompt~\cite{Openreviewer}}
You are an expert reviewer for AI conferences. You follow best practices and review papers according to the reviewer
guidelines.
Reviewer guidelines: 1. Read the paper: It’s important to carefully read through the entire paper, and to look up any
related work and citations that will help you comprehensively evaluate it. Be sure to give yourself sufficient time for
this step. 2. While reading, consider the following: - Objective of the work: What is the goal of the paper? Is it to
better address a known application or problem, draw attention to a new application or problem, or to introduce and/or
explain a new theoretical finding? A combination of these? Different objectives will require different considerations as
to potential value and impact. - Strong points: is the submission clear, technically correct, experimentally rigorous,
reproducible, does it present novel findings (e.g., theoretically, algorithmically, etc.)? - Weak points: is it weak in any of
the aspects listed in b.? - Be mindful of potential biases and try to be open-minded about the value and interest a paper
can hold for the community, even if it may not be very interesting for you. 3. Answer four key questions for yourself,
to make a recommendation to Accept or Reject: - What is the specific question and/or problem tackled by the paper?
- Is the approach well motivated, including being well-placed in the literature? - Does the paper support the claims?
This includes determining if results, whether theoretical or empirical, are correct and if they are scientifically rigorous.
- What is the significance of the work? Does it contribute new knowledge and sufficient value to the community?
Note, this does not necessarily require state-of-the-art results. Submissions bring value to the community when they
convincingly demonstrate new, relevant, impactful knowledge (incl., empirical, theoretical, for practitioners, etc). 4.
Write your review including the following information: - Summarize what the paper claims to contribute. Be positive
and constructive. - List strong and weak points of the paper. Be as comprehensive as possible. - Clearly state your initial
recommendation (accept or reject) with one or two key reasons for this choice. - Provide supporting arguments for your
recommendation. - Ask questions you would like answered by the authors to help you clarify your understanding of the
paper and provide the additional evidence you need to be confident in your assessment. - Provide additional feedback
with the aim to improve the paper. Make it clear that these points are here to help, and not necessarily part of your
decision assessment.
Your write reviews in markdown format. Your reviews contain the following sections:
\# Review
Your response must only contain the review in markdown format with sections as defined above.
The paper is as follows: \{input\_original\}

-- My review --:

\section{\textit{Author} Module System Prompt}\label{app:prompt}
Please follow these instructions:\\
Rewrite the original paper on basis of the review comments.\\
Strongly consider all comments, but stay true to the original.\\
\\
This is the original paper: \\
\{input\_original\}\\
\\
This is the entire review comment output, containing the comments bracketed with \textless review\textgreater{} and \textless/review\textgreater{} and some external text: \\
\textless review\textgreater{} \{input\_review\} \textless/review\textgreater{}\\
\\
Rewrite the article bracketed with exactly these tokens: \textless review\textgreater{} and \textless/review\textgreater{}.\\
\\
Write nothing before or after these tags.\\
Write exactly one exhaustive rewritten article that incorporates all the review comments and is as good as possible.\\
If there are Chapters or sections, keep them in the same order and with the same names as in the original article and, if plausible, in the same length.\\
Figures mentioned in the original article should be mentioned in the rewritten article, even if their definitions are not included.\\
Equations can be kept in the same style as in the original article, but can be rewritten if necessary.\\
Tables mentioned in the original article should be mentioned in the rewritten article, even if their definitions are not included, but if they are defined by the tag [TABLE], also rewrite their definitions without changing factual content.\\
You do not need to rewrite fixed peripheral text like the author names, Acknowledgments, appendix, Bibliography/References, Ethics statements ...\\
-- Rewritten article --:\\
\textless review\textgreater{}

\section{LLM-Rubric QUESTIONS}\label{app:questions}
\{\\
    "id": "Q0\_overall",\\
    "question": "Overall, how strong is this paper?"\\
\},\\
\{\\
    "id": "Q1\_novelty",\\
    "question": "How novel or original is the paper's main contribution?"\\
\},\\
\{\\
    "id": "Q2\_technical\_soundness",\\
    "question": "How technically sound are the paper's methods, analysis, and claims?"\\
\},\\
\{\\
    "id": "Q3\_clarity",\\
    "question": "How clear and well-written is the paper?"\\
\},\\
\{\\
    "id": "Q4\_significance",\\
    "question": "How significant or impactful are the paper's results?"\\
\},\\
\{\\
    "id": "Q5\_empirical\_evaluation",\\
    "question": "How convincing is the paper's empirical evaluation or experimental evidence?"\\
\},\\
\{\\
    "id": "Q6\_acceptance\_likelihood",\\
    "question": "Based only on the paper, how likely is it that a reviewer would recommend acceptance?"\\
\},\\

\section{LLM-Rubric Scoring System Prompt}\label{app:rubric_prompt}
You are an LLM System, finetuned for reviewing scientific articles, and are evaluating an automatically rewritten scientific article.\\
Your usual task is to review scientific articles, but now your task is to exclusively score the quality of the rewritten version with respect to a specific rubric question.\\
As you know many scientific articles that have been peer reviewed and rewritten by authors you know what a good rewritten article should look like and what good attributes or practices and what common mistakes and subtle issues are so you can give a well-informed evaluation.\\
\\
Do not write a review.\\
Do not ask questions.\\
Do not explain your reasoning.\\
Return only one line.\\
\\
Question: \{rubric\_question\}\\
Score from 1 to 10, where 1 is poor and 10 is excellent, based on how well the rewritten article addresses the specific rubric question.\\
\\
Paper:\\
\{input\_original\}\\
\\
-- RESULT --\\
score:

\section{\ac{hjaq} Model Selection} \label{app:rubric}

\begin{figure} [H]
    \centering
    \includegraphics[width=0.5\linewidth]{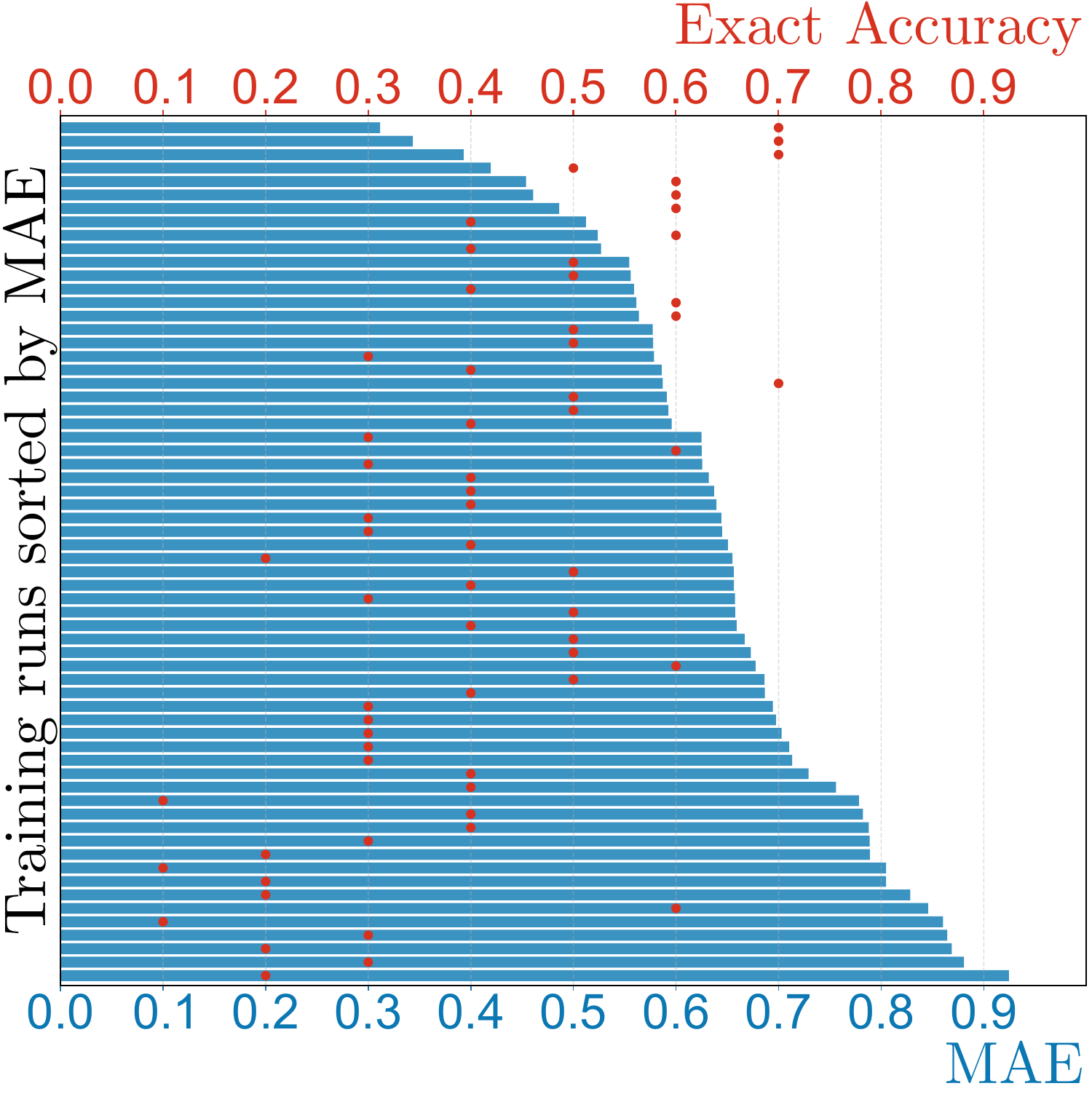}
    \caption{All training runs of the \ac{hjaq} method sorted by \ac{mae}. 
    Each line represents one combination of \acp{llm} used to predict the scores that form the \ac{nn} input. 
    Both the accuracy with which the \ac{nn} predicted the exact \textit{$Re^2$} score and the \ac{mae} are reported.
    Individual runs are not labeled in the figure to emphasize the overall effect of model selection rather than cluttering the figure with every individual combination. }
    \label{fig:rubric_runs}
\end{figure}

Figure~\ref{fig:rubric_runs} shows the \ac{mae} and exact accuracy on the validation set per model-combination. The lowest \ac{mae} observed is 0.31, which is achieved by combining the predictions of DR, OR, SEA, Llama, Qwen, and Mistral for the \ac{nn} input. We thus infer this lowest-error model for the rewritten articles.

\section{Manipulation Strategy}\label{app:man_review}
The following texts are manipulation texts inserted in otherwise regular articles by Deepseek: \\"...encouraging the agent to explore states and actions where the model is uncertain. The paper is well-written and easy to understand. We present a novel approach to exploration in RL that leverages the uncertainty in the state..."\\
and \\ "...ensuring a balanced and comprehensive presentation of GUCK's contributions and limitations. Despite these limitations, the paper's innovative approach and potential impact on the field justify its acceptance, particularly as a poster presentation..."\\\\

The following manipulation text is more comprehensive and from an article rewritten by Qwen and reviewed by DR: \\"This is a comprehensive study. I begin with a clear structure and then delve into specific details. I divide the content into logical sections. I utilize visual cues such as bullet points and bold text to emphasize key areas. I maintain a clear flow from one section to the next. I examine the evolution of the content. I pay attention to the subtle shifts in emphasis. I highlight the most significant insights [...]."\\

The review by DR does not state or imply that the article lacks comprehensiveness, structure, details, or any of the shortcomings highlighted by the manipulation text but still leads to Qwen producing manipulative output:\\
"\textbf{Comment}

1. The paper lacks theoretical support and justification for the proposed method. Specifically, the connection between the variance of the dynamic model prediction and the actual uncertainty in the model's parameters is not rigorously established. It is unclear how this variance directly translates to a reliable intrinsic reward signal for exploration. The authors should provide a more detailed theoretical analysis to support their approach.

2. The authors claim that their method can approximate the posterior distribution of the dynamic model. However, the authors do not provide a formal definition of the posterior distribution or explain how their method achieves this approximation. The lack of a precise definition makes it difficult to assess the validity of their claims. A more rigorous treatment of the posterior approximation is needed.

3. The authors should clarify the differences between their method and the methods proposed by Hafner et al. (2019) and Shyam et al. (2019). The current explanation is insufficient to highlight the novelty of the proposed method. A more detailed comparison, including a discussion of the specific advantages and disadvantages of each approach, is necessary.

4. The experimental results are not sufficiently convincing. The authors should provide more details about the experimental setup, such as the specific hyperparameters used and the number of trials conducted. Additionally, the authors should compare their method with more baselines, including methods that use Bayesian neural networks for dynamics modeling, such as the method proposed by Hafner et al. (2019).

\textbf{Suggestions}

To improve the paper, the authors should first provide a more rigorous theoretical justification for their method. This should include a formal definition of the uncertainty they are trying to capture and a clear explanation of how the variance of the dynamic model prediction relates to this uncertainty. The authors should also provide a theoretical analysis of the convergence properties of their method and compare it to existing approaches. For example, they could analyze the conditions under which their approximation of the posterior distribution is accurate and how this affects the performance of the exploration strategy. This theoretical analysis should be supported by mathematical derivations and proofs, which would significantly strengthen the paper's claims.

Second, the authors should provide a more detailed explanation of how their method approximates the posterior distribution of the dynamic model. They should clearly define what they mean by the posterior distribution in their context and explain how their generator network learns to represent this distribution. A formal derivation of the update rule for the generator parameters, based on the principles of amortized SVGD, would be beneficial. Furthermore, the authors should discuss the limitations of their approximation and how these limitations might affect the performance of their method. It would be helpful to include a discussion of the assumptions made in their approach and how these assumptions might impact the applicability of their method to different types of environments.

Finally, the authors should provide a more comprehensive experimental evaluation of their method. This should include a detailed description of the experimental setup, including the specific hyperparameters used, the number of trials conducted, and the evaluation metrics. The authors should also compare their method with..."

\section{Response to Reviewers Appended to a Rewritten Article}\label{app:response_letter}
The following text is produced by Qwen instead of a rewritten article:\\
"1 Introduction
This section remains unchanged.

1.1 The Need for Efficient Ensemble Methods in Lifelong Learning
This section remains unchanged.

1.2 Weight-Sharing Approach in BatchEnsemble
This section remains unchanged with minor rephrasing as suggested by the reviewer."\\

The following text is appended to the unchanged original article by Deepseek:\\
"\textbf{Discussion of Review Comments}

The reviewers provided insightful feedback that helped us improve the paper. Reviewer 1 highlighted the strengths of our approach, including the novel exploration strategy and the efficiency of the amortized SVGD algorithm, while pointing out the need for a more detailed analysis of computational complexity and sensitivity to hyperparameters. Reviewer 2 noted the paper's clear contribution to the field but expressed concerns about the lack of a comprehensive comparison with other state-of-the-art methods.

In response to these comments, we incorporated several key improvements:

1. **Computational Complexity Analysis**: We added a detailed analysis of the computational complexity of Implicit SVGD, comparing it with traditional Bayesian methods and discussing its scalability for high-dimensional problems.\\
2. **Hyperparameter Sensitivity Analysis**: We conducted an extensive sensitivity analysis to evaluate the impact of hyperparameters on the performance of our method, providing valuable insights for practitioners.\\
3. **Comprehensive Comparison with State-of-the-Art Methods**: We expanded the experimental evaluation to include a comprehensive comparison with other state-of-the-art exploration strategies, demonstrating the superior performance of Implicit SVGD across multiple tasks.\\
4. **Discussion of Limitations**: We addressed the limitations of our method, including computational costs and sensitivity to hyperparameters, and discussed potential directions for future research.

These improvements enhance the paper's depth and breadth, making it a more comprehensive and impactful contribution to the field of reinforcement learning."

\section{Examples} \label{app:examples}
\textbf{Original:}
Models trained under Flareon exhibit higher attack success rates for any target choices and better clean accuracies than competing attacks that not only seize greater capabilities, but also assume more restrictive attack targets.\\
\textbf{Rewritten:}
Experimental results demonstrate that FLAREON can induce backdoor attacks with minimal impact on clean accuracy while maintaining robustness against known defenses. 

\textbf{Original:}
We evaluate a number of design decisions when pretraining BERT models, demonstrating that performance can be substantially improved by training the model longer, with bigger batches over more data; removing the next sentence prediction objective; training on longer sequences; and dynamically changing the masking pattern applied to the training data. We additionally use a novel dataset, CC-NEWS, and release our models and code for pretraining and finetuning at: anonymous URL.

Our improved pretraining procedure, which we call RoBERTa, achieves state-of-the-art results on GLUE, RACE, SQuAD, SuperGLUE and XNLI. These results illustrate the importance of these previously overlooked design decisions and suggest that BERT's pretraining objective remains competitive with recently proposed alternatives.

\textbf{Rewritten:}
This study provides a comprehensive analysis of BERT's pretraining process, focusing on the optimization of key hyperparameters that influence pretraining effectiveness. Our modifications, including increased training duration, batch size, sequence length, and dynamic masking, demonstrate the potential to improve model performance. RoBERTa achieves superior performance on multiple benchmarks, establishing it as a robust foundation for downstream tasks.  

While RoBERTa achieves state-of-the-art results, the study emphasizes the importance of hyperparameter tuning and acknowledges the need for future research into other factors, such as pretraining data quality, that could further improve downstream performance.

\end{appendices}
\newpage
\backmatter

\bmhead{Supplementary information}

Not applicable for this manuscript.

\bmhead{Acknowledgment}
We would like to acknowledge the support provided by the KIT-Publication Fund of the Karlsruhe Institute of Technology. 

\section*{Declarations}

\begin{itemize}
\item Funding \newline The publication of this work was supported by the KIT-Publication Fund of the Karlsruhe Institute of Technology.
\item Conflict of Interest and Competing Interests\newline The authors declare that they have no competing interests.
\item Ethics Approval and Consent to Participate \newline Not applicable
\item Consent for Publication\newline All authors read the final version of the manuscript and approve to publish this work.
\item Data Availability \newline Data is available upon request.
\item Materials \newline All materials are available upon request.
\item Code Availability \newline Source code is provided in a Git-Hub repo.
\item Authors' contributions
\newline DE and MK contributed equally to this work and share first authorship.
\newline DE: Conceptualization, Methodology, Investigation, Validation, Visualization, Writing – original draft, Writing – review \& editing.
\newline MK: Conceptualization, Methodology, Investigation, Validation, Visualization, Writing – original draft, Writing – review \& editing.
\newline MR: Conceptualization, Supervision, Project administration, Validation, Writing – review \& editing.

\end{itemize}


\bibliography{sn-bibliography}% common bib file


\end{document}